%% file: main.tex
\documentclass[10pt,twocolumn,letterpaper]{article}

\usepackage[pagenumbers]{cvpr} 

\input{preamble}
\definecolor{cvprblue}{rgb}{0.21,0.49,0.74}
\usepackage[pagebackref,breaklinks,colorlinks,allcolors=cvprblue]{hyperref}

\usepackage[utf8]{inputenc} 
\usepackage[T1]{fontenc}    
\usepackage{hyperref}       
\usepackage{url}            
\usepackage{booktabs}       
\usepackage{amsfonts}       
\usepackage{nicefrac}       
\usepackage{microtype}      
\usepackage{xcolor}         

\usepackage{graphicx}
\usepackage{booktabs}

\usepackage[accsupp]{axessibility}  

\usepackage{hyperref}

\usepackage{orcidlink}

\usepackage{booktabs}
\usepackage{graphicx}
\usepackage[table]{xcolor}
\usepackage{pifont}
\usepackage{xspace}
\usepackage{colortbl}
\usepackage{multirow}
\usepackage{caption}
\usepackage{pifont}
\usepackage{amsmath}       
\usepackage{algorithm}     
\usepackage{algpseudocode} 

\usepackage{titletoc}

\definecolor{GreenColor}{rgb}{0.137,0.573,0.565}
\definecolor{yzybest}{rgb}{0.98, 0.8, 0.8}
\definecolor{yzysecond}{rgb}{0.99, 0.88, 0.77}
\definecolor{tocred}{RGB}{149,0,0}

\newcommand{\firstc}{\cellcolor{yzybest}}
\newcommand{\secondc}{\cellcolor{yzysecond}}
\newcommand{\cg}{\color{gray!60}}

\def\confName{CVPR}
\def\confYear{2027}

\title{Construct3R: Constructivist Perception for Long-Sequence 3D Reconstruction}

\author{
Jing Gao,\negmedspace\textsuperscript{1,2}
Wei Wang,\negmedspace\textsuperscript{1,2 $\dagger$}
Yao Zhao\textsuperscript{1,2} \vspace{1ex} \\
\textsuperscript{1}Institute of Information Science, Beijing Jiaotong University \\
\textsuperscript{2}Visual Intelligence + X International Cooperation Joint Laboratory of the Ministry of Education
}

\begin{document}

\twocolumn[{
    \renewcommand\twocolumn[1][]{#1}
    \maketitle
    \begin{center}
        \captionsetup{type=figure}
        \centering
        \includegraphics[width=1.0\textwidth]{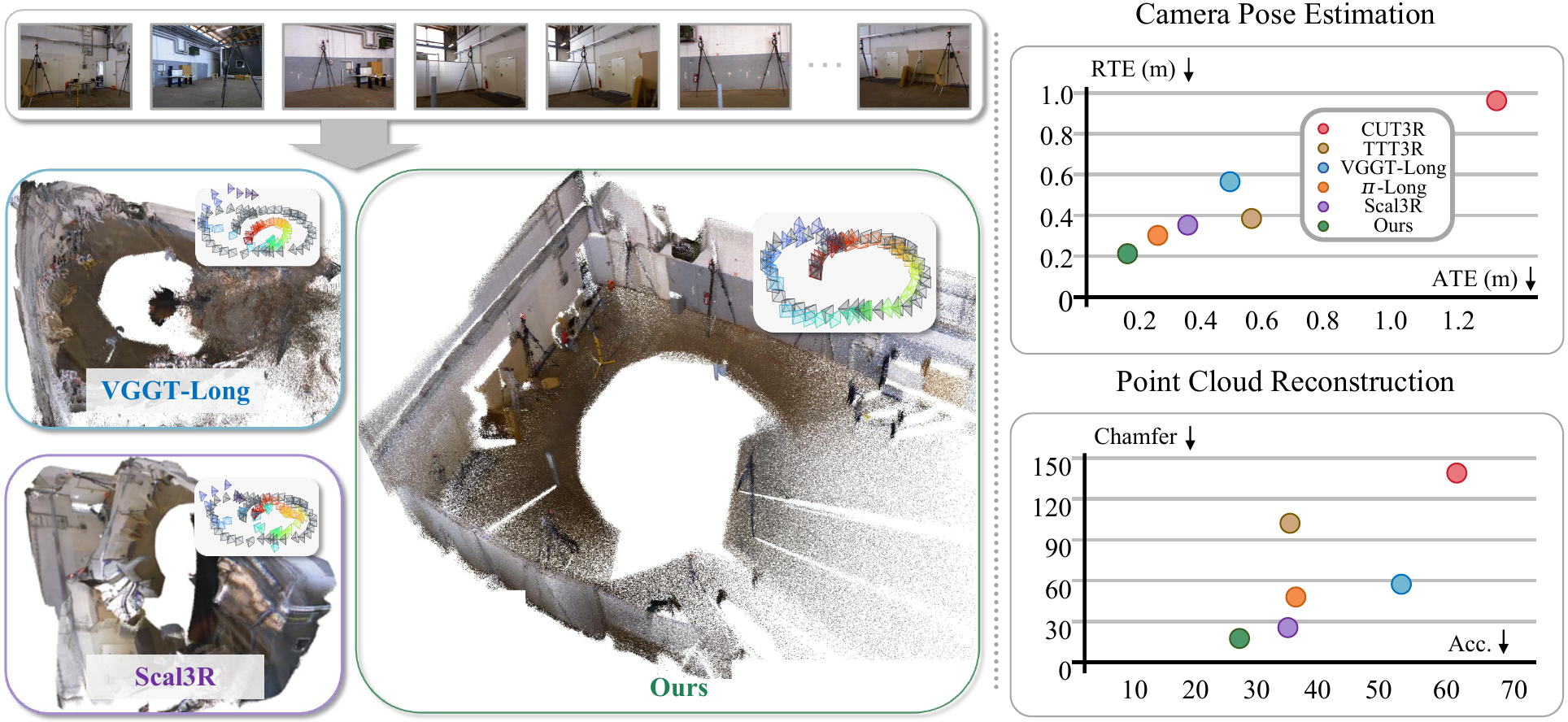}
        \caption{
        \textbf{Qualitative and quantitative results of point-cloud reconstruction and camera pose estimation.}
        Construct3R is a 3D constructivist association system that maintains a persistent spatial understanding of the environment throughout long-sequence reconstruction, enabling more complete and geometrically consistent reconstructions and more accurate camera pose estimation than existing methods.
}
        \label{fig:teaser}
        \vspace{1em}
    \end{center}
}]

\begingroup
\renewcommand{\thefootnote}{\fnsymbol{footnote}}
\footnotetext[2]{Corresponding Author.}
\endgroup

\input{sec/0_abstract}
\input{sec/1_intro}

\input{sec/2_related}

\input{sec/3_method}

\input{sec/4_exps}
\input{sec/5_conclusion}
\section{LLM Usage Statement}
During the preparation of this manuscript, the authors used ChatGPT (OpenAI) to improve the language, grammar, and readability of the manuscript. The authors reviewed and edited all AI-assisted output and take full responsibility for the accuracy, originality, and integrity of the final manuscript.
{
    \small
    \bibliographystyle{ieeenat_fullname}
    \bibliography{main}
}
\clearpage

\input{sec/6_appendix}
\end{document}

%% file: sec/0_abstract.tex
\vspace{6em}
\begin{abstract}
Human perception extends beyond immediate visual observations, enabling us to actively reconstruct a coherent spatial world by integrating current observations with accumulated experiences.
Inspired by this constructivist perception theory, we introduce Construct3R for long-sequence 3D reconstruction.
Our method reconstructs scenes by progressively building and leveraging an understanding of their spatial structure.
Construct3R progressively builds a structured memory atlas by accumulating recognizable spatial memories from local observations.
By associating incoming observations with accumulated memories, our method establishes reliable spatial associations across adjacent and revisited subsequences.
These associations guide the refinement of global scene geometry and camera poses, while the refined reconstruction continuously updates the memory atlas.
Extensive experiments on camera pose estimation, point-cloud reconstruction, and downstream spatial reasoning demonstrate that our system achieves comparable performance to existing baselines, highlighting the effectiveness of constructivist-inspired spatial memory for long-sequence 3D reconstruction and broader spatial understanding tasks.

\end{abstract}

%% file: sec/1_intro.tex
\section{Introduction}
\label{sec:intro}

Humans possess a remarkable ability to understand the environment: 
we actively maintain a spatial understanding of the world by instinctively integrating incoming observations with prior knowledge.  This capability is well defined  by a core philosophical theory referred to as constructivist perception~\cite{gregory1980perceptions}.
For example, when wandering in a room as Figure 1, we continuously receive new observations with occluded objects, locating their position and constructing their underlying association to maintain a persistent spatial memory of the environment~\cite{thielen2019neuroimaging,dicarlo_how_2012,epstein_cortical_1998}. 
When revisiting the same scene, 
it's intuitive to utilize the established constructivist association to recognize familiar regions, accumulate new observation into prior experiences, and progressively refine our spatial memory of the entire scene~\cite{janzen_selective_2004,o1979precis,wang2026cognimap3d}.

Building on these insights, we aim to develop a 3D constructivist association system that similarly maintains a persistent spatial understanding of the environment throughout long-sequence reconstruction.
The challenge lies in developing systems capable of simultaneously:(1) building recognizable spatial memories from local observations; (2) associating incoming observations with existing spatial memories and establishing stable spatial relationships between them; and (3) refining global scene geometry and camera poses with persistent spatial memory.

Recent work on long-sequence 3D reconstruction mainly follows two directions.
Streaming methods~\cite{wang2025continuous,chen2025ttt3r} process video frames sequentially while updating a compact latent memory over time.
While continuously processing entire video sequences, these methods struggle to reliably associate incoming observations with earlier scene memories, particularly when revisiting distant regions.
To alleviate this limitation, subsequence-based methods~\cite{deng2025vggt,xie2026scal3r} partition long videos into overlapping subsequences, reconstruct each subsequence with a strong feed-forward foundation model~\cite{wang2025vggt,wang2025pi,keetha2025mapanything}, and merge the partial reconstructions into a global scene.
However, incomplete local observations make it difficult to establish stable spatial structures, which are essential for accurate camera pose estimation and high-quality 3D reconstruction.

Building on constructivist perception and recent advances in subsequence-based reconstruction, we present \textbf{Construct3R}, a long-sequence 3D reconstruction framework that maintains a persistent spatial understanding of the environment through three key components: (1) a structured memory atlas that builds recognizable spatial memories by integrating geometric and semantic features from local observations, progressively updating and consolidating these memories throughout reconstruction; (2) a stable spatial association mechanism that associates observations from incoming subsequences with existing spatial memories, establishing reliable associations across both adjacent and revisited subsequences; and (3) a geometrically consistent Refinement strategy that progressively refines global scene geometry and camera poses using the spatial relationships.

Specifically, given a long video, Construct3R first partitions it into overlapping subsequences and reconstructs local geometry using a feed-forward foundation model. For each subsequence, our structured memory atlas extracts geometric features from the reconstruction and enriches them with instance-level semantics from input images, forming recognizable spatial memories that can be progressively consolidated. Our spatial association mechanism then matches incoming observations with existing spatial memories and validates candidate correspondences using complementary semantic and geometric evidence, establishing reliable spatial associations across adjacent and revisited subsequences. Once these associations are confirmed, our geometrically consistent Refinement strategy progressively aligns camera poses and scene geometry across subsequences, while updating and consolidating the spatial memories accordingly.

We evaluate \textbf{Construct3R} on various tasks, including camera pose estimation, 3D reconstruction, and video spatial understanding and reasoning. Our method achieves competitive performance across multiple long-sequence benchmarks. Our experiments demonstrate that the system can effectively recognize revisited regions and integrate new observations with accumulated spatial memories, thereby maintaining a coherent spatial understanding of the environment throughout long-sequence reconstruction.

%% file: sec/2_related.tex
\section{Related Work}
\label{sec:related}

\subsection{Foundation Models for 3D Reconstruction}

Recent 3D reconstruction has been substantially advanced by feed-forward geometric foundation models that directly infer scene geometry and camera parameters from RGB images, moving beyond conventional multi-stage Structure-from-Motion (SfM)~\cite{wilson2014robust,wu2013towards,schonberger2016structure,agarwal2011building,snavely2006photo,lee2025dense,liu2024robust,he2024detector,pan2024global} and Multi-View Stereo (MVS)~\cite{goesele2007multi,furukawa2009accurate,galliani2015massively,schonberger2016pixelwise,xu2019multi,wang2023adaptive,yuan2024sd,chen2024multiview,yuan2025dvp} pipelines.
DUSt3R~\cite{wang2024dust3r} pioneered this direction by predicting aligned pointmaps from image pairs without requiring known poses or explicit geometric optimization.
MASt3R~\cite{leroy2024grounding} further strengthens this formulation with improved local matching, leading to more reliable correspondences and stronger geometric reconstruction.
Subsequent works extend this paradigm beyond pairwise reconstruction.
For example, Fast3R~\cite{yang2025fast3r} processes many views jointly in a single forward pass, reducing the need for costly pairwise matching and global alignment.
Recent multi-view foundation models such as VGGT~\cite{wang2025vggt}, $\pi^3$~\cite{wang2025pi}, and MapAnything~\cite{keetha2025mapanything} further regress camera parameters and dense 3D geometry from flexible multi-view inputs, substantially improving local multi-view reconstruction quality.
These models provide strong geometric priors for scene reconstruction, but their direct multi-view interaction remains difficult to scale to long video sequences for memory and context-length limitations.

\begin{figure*}[t]
  \centering
  \includegraphics[width=\textwidth]{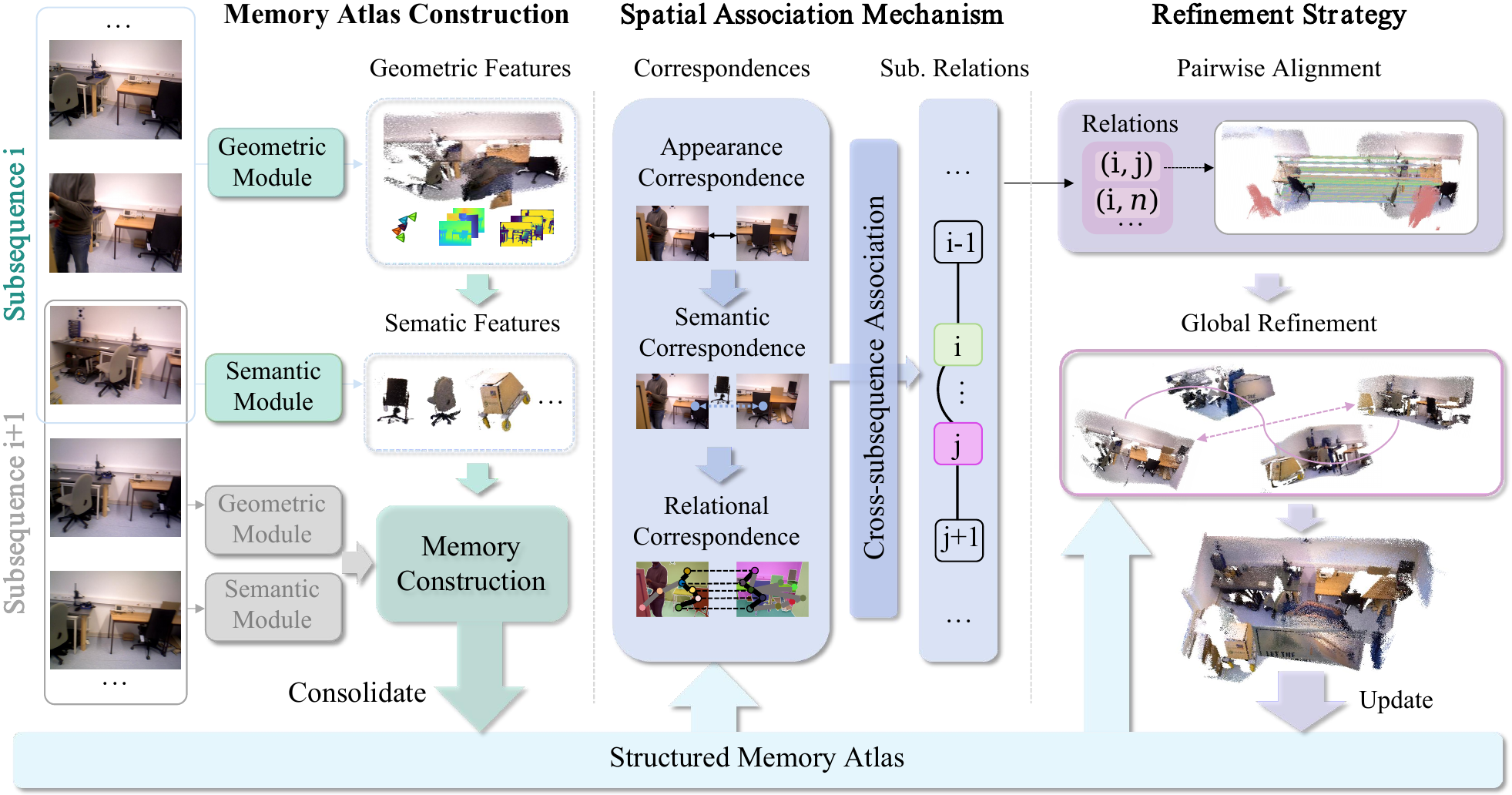}
  \vspace{-1.5em}
  \caption{\textbf{Overview of Construct3R.}
  Given a long image sequence divided into subsequences, Construct3R constructs a structured memory atlas to accumulate spatial memories.
  Cross-subsequence associations leverage these accumulated memories to guide pairwise alignment and global refinement, recovering geometrically consistent scene geometry and camera poses while continuously updating the memory atlas.
}
  \label{fig:method}
  \vspace{-1.0em}
\end{figure*}

\subsection{Long-Sequence Reconstruction}

Extending feed-forward reconstruction to long sequences has emerged as an active research direction. Existing approaches can be categorized into two paradigms.
One direction adopts streaming formulations, where frames are processed sequentially while an evolving latent state is maintained over time.
CUT3R~\cite{wang2025continuous} enables continuous 3D perception through recurrent state updates, while TTT3R~\cite{chen2025ttt3r} improves length generalization through adaptive memory updates.
Despite enabling continuous reconstruction over long sequences, these methods may struggle to reliably associate incoming observations with earlier scene memories, particularly when revisiting distant regions.

To alleviate these limitations, subsequence-based methods partition long videos into overlapping subsequences, reconstruct local geometry using powerful feed-forward models, and merge the partial reconstructions into a global scene.
VGGT-Long~\cite{deng2025vggt} scales VGGT~\cite{wang2025vggt} to kilometer-scale monocular RGB sequences through chunk-based processing, overlapping alignment, and lightweight loop-closure optimization.
Scal3R~\cite{xie2026scal3r} improves large-scale reconstruction with scalable test-time training and a neural global context representation for better long-range reasoning.
While these methods improve reconstruction scalability and global consistency, they still rely heavily on point-level correspondences, making it challenging to establish reliable associations across incomplete observations under large viewpoint changes and occlusions. In contrast, Construct3R maintains a persistent spatial understanding of the environment to enable more coherent long-sequence reconstruction.

%% file: sec/3_method.tex
\section{Methods}
\label{sec:methods}

As illustrated in Fig.~\ref{fig:method}, Construct3R progressively builds and leverages spatial memories to maintain a coherent spatial understanding throughout long-sequence reconstruction, comprising three components: a Structured Memory Atlas (Sec.~\ref{sec:structured_evidence}), a Spatial Association Mechanism (Sec.~\ref{sec:evidence_association}), and a Geometrically Consistent Refinement Strategy (Sec.~\ref{sec:spatial_reconstruction}).

\subsection{Structured Memory Atlas}
\label{sec:structured_evidence}

\paragraph{Local Geometric Features.}
Given a long image sequence $\mathcal{I}={I_t}_{t=1}^{N}$, we partition it into overlapping subsequences following existing subsequence-based approaches~\cite{deng2025vggt,xie2026scal3r}. The $k$-th subsequence $\mathcal{S}^{(k)}$ contains $L$ frames, with $O$ frames shared between adjacent subsequences.
To provide geometric evidence for spatial memory construction, we employ a feed-forward 3D reconstruction foundation model~\cite{wang2025pi} to predict local point maps $\mathbf{P}^{(k)}$, geometric confidence maps $\mathbf{C}^{(k)}$, and camera poses $\mathbf{T}^{(k)}$ for each subsequence.

\paragraph{Local Semantic Features.}
Individual frames often provide only partial observations of objects due to viewpoint changes and occlusions, making it difficult to establish recognizable semantic representations from isolated observations. To gather complementary semantic evidence across different observations, we uniformly select a set of anchor frames from each subsequence $\mathcal{S}^{(k)}$ and perform lightweight query-based instance discovery following~\cite{ye2025entitysam}. Each discovered instance $q \in {1,\ldots,Q_k}$ is initialized with a mask prompt $\tilde{\mathbf{m}}{q}^{(k)}$ and an object feature $\tilde{\mathbf{z}}{q}^{(k)}$. To associate these fragmented instance observations over time, we employ~\cite{carion2025sam} to propagate the initialized mask prompts throughout the subsequence, establishing temporally consistent mask tracks for individual objects. 
By aggregating their semantic features and frame-level locations across observations, we consolidate partial visual evidence into recognizable and temporally coherent instance representations, providing semantic anchors for subsequent spatial memory construction.

\vspace{-1em}

\paragraph{Spatial Memory Construction.}
To transform these temporally consistent instance representations into recognizable spatial memories, we further associate their semantic identities with the reconstructed local 3D geometry. Specifically, the tracked instance masks link semantic features and multi-frame observations to their corresponding geometric evidence in the local point maps. This allows fragmented geometric observations of the same object to be organized under a consistent instance identity, forming structured spatial memory entries for each subsequence. The resulting memory entries are represented as
\begin{equation}
\mathcal{E}^{(k)}
=
\left\{
\ell_i^{(k)}
\right\}_{i=1}^{N_k},
\qquad
\ell_i^{(k)}
=
\left(
a_i,
M_i,
V_i,
P_i,
\mathbf{z}_i
\right),
\end{equation}
where $a_i$ denotes the local instance identifier, $M_i$ represents its temporally consistent mask track, $V_i$ contains the visible frames, $P_i$ stores the corresponding frame-level 2D locations, and $\mathbf{z}_i$ denotes the aggregated instance feature. Through the instance masks, each memory entry is further grounded in the corresponding local 3D point maps and geometric confidence estimates.
These structured memories preserve object identities and geometric evidence as reusable spatial anchors for cross-subsequence association.

\vspace{-1em}

\paragraph{Memory Consolidation and Update.}
Local spatial memories preserve recognizable object identities within individual subsequences, yet observations of the same physical object may remain fragmented across distant subsequences. To maintain a coherent spatial memory throughout reconstruction, we progressively consolidate these fragmented observations using the established spatial associations and refined geometry from Secs.~\ref{sec:evidence_association} and~\ref{sec:spatial_reconstruction}. Specifically, we first extract the global 3D support of each instance from the aligned point maps using its temporally consistent 2D masks. We then identify observations of the same physical object across different subsequences based on their geometric overlap and semantic feature consistency. These observations are progressively merged into persistent instance records, integrating complementary semantic and geometric evidence. The resulting structured memory atlas is defined as
\begin{equation}
\begin{aligned}
\mathcal{B}
&=
\left\{
g_m
\right\}_{m=1}^{M},
\qquad
g_m
=
\left(
\mathrm{id}_m,
\mathcal{O}_m,
\mathcal{G}_m,
\mathcal{D}_m
\right),
\\
\mathcal{O}_m
&=
\left\{
(k,i,\ell_i^{(k)})
\mid
\ell_i^{(k)} \mapsto g_m
\right\},
\\
\mathcal{G}_m
&=
\left(
\mathbf{X}_m,
\mathbf{C}_m
\right),
\qquad
\mathcal{D}_m
=
\left(
\mathbf{c}_m,
\mathbf{b}_m,
\bar{\mathbf{z}}_m,
\mathcal{R}_m
\right).
\end{aligned}
\end{equation}
Here, $\mathrm{id}_m$ denotes the persistent identity of the $m$-th instance, and $\mathcal{O}_m$ contains its accumulated local observations. $\mathcal{G}_m$ represents the consolidated geometric evidence, including global 3D point support $\mathbf{X}_m$ and the associated confidence $\mathbf{C}_m$. $\mathcal{D}_m$ stores the spatial and semantic attributes, including the 3D location $\mathbf{c}_m$, spatial attribute $\mathbf{b}_m$, aggregated instance feature $\bar{\mathbf{z}}_m$, and object-level spatial relationships $\mathcal{R}_m$.
As reconstruction progresses, the memory atlas incorporates new  observations and refined geometric evidence, maintaining consistent instance identities and spatial relationships across the scene. This persistent spatial memory provides reusable scene knowledge for spatial association and downstream spatial understanding and reasoning.

\subsection{Spatial Association Mechanism}
\label{sec:evidence_association}

\paragraph{Appearance Correspondence.}
We first identify potential long-range revisits through frame-level appearance correspondence between incoming observations and historical frames. Following~\cite{deng2025vggt}, we employ a frame-level loop detector to retrieve candidate frame pairs $(u,v)$ with an appearance-based similarity score $s_{\mathrm{det}}(u,v)$. Since visual appearances may vary significantly under viewpoint changes and occlusions, these correspondences serve as coarse revisit candidates rather than reliable spatial associations.

\paragraph{Semantic Correspondence.}
We leverage recognizable instance representations stored in spatial memories to establish semantic correspondences across candidate subsequences. Given two memory entries $\ell_i^{(k)}\in\mathcal{E}^{(k)}$ and $\ell_j^{(l)}\in\mathcal{E}^{(l)}$ from the corresponding subsequences, we compute the cosine similarity between their aggregated instance features $\mathbf{z}_i^{(k)}$ and $\mathbf{z}_j^{(l)}$. Mutual nearest-neighbor matching is applied to obtain candidate instance correspondences $\mathcal{P}_{kl}$. The semantic consistency score $s_{\mathrm{sem}}(k,l)$ is computed as the average similarity of the matched instances, measuring the agreement of recognizable object identities across observations.

\paragraph{Relational Correspondence.}
We further exploit the relative spatial relationships among instances to verify the structural consistency of candidate correspondences. Unlike individual semantic features, which may be ambiguous in environments containing repeated objects, the relative spatial arrangements of multiple instances provide complementary evidence for distinguishing revisited regions. Specifically, we estimate the 3D centers of matched instances from their masked local geometry and compare their relative spatial configurations across subsequences. This produces a relational consistency score $s_{\mathrm{rel}}(k,l)$, measuring whether the matched instances preserve consistent spatial relationships across partial observations.

\vspace{-1em}

\paragraph{Cross-subsequence Association.}
We integrate these complementary correspondences to establish reliable spatial associations across both adjacent and revisited subsequences. Adjacent associations are established through overlapping observations, while long-range revisit associations are determined by jointly considering appearance similarity, semantic consistency, and relational consistency. These associations connect incoming observations with accumulated spatial memories, providing spatial constraints for subsequent geometric alignment and global reconstruction refinement.

\subsection{Geometrically Consistent Refinement Strategy}
\label{sec:spatial_reconstruction}

\paragraph{Pairwise Alignment.}
We leverage the established spatial associations to estimate geometrically consistent pairwise alignments between subsequences. Existing confidence-based alignment methods~\cite{deng2025vggt} primarily select high-confidence geometric points, which may overlook structurally informative objects under viewpoint changes, occlusions, and incomplete local observations. Consequently, the selected correspondences may concentrate on large planar regions while excluding recognizable static objects that provide complementary spatial constraints. To address this limitation, we incorporate instance-level spatial memories to preserve geometrically consistent object regions.

For each associated subsequence pair $(u,v)$, we first select candidate correspondences from the local point maps and geometric confidence maps. Given an initial relative transformation $\widehat{\mathbf{T}}_{uv}$, we evaluate the geometric consistency of each instance region through its reprojection discrepancy:
\begin{equation}
\delta(o)
=
\frac{1}{|\Omega_o|}
\sum_{p\in\Omega_o}
\left\|
\pi\!\left(
\widehat{\mathbf{T}}_{uv}\mathbf{P}^{(u)}(p)
\right)
-
\phi_{uv}(p)
\right\|_2 ,
\end{equation}
where $\Omega_o$ denotes the valid correspondence pixels within instance region $o$, $\mathbf{P}^{(u)}(p)$ represents the local 3D point at pixel $p$, $\widehat{\mathbf{T}}_{uv}$ denotes the initial relative transformation, $\pi(\cdot)$ is the projection function, and $\phi_{uv}(p)$ denotes the corresponding pixel location in subsequence $v$. A large $\delta(o)$ indicates inconsistent geometric support, potentially arising from dynamic objects, inaccurate tracking, or unreliable local predictions. We exclude these inconsistent regions and select the final alignment correspondences from the remaining regions by jointly considering geometric confidence and spatial coverage. This preserves structurally informative static objects as reliable geometric constraints, improving pairwise alignment across partial observations.

\paragraph{Global Refinement.}
We integrate the established pairwise alignments into a global optimization framework to improve geometric consistency across subsequences. However, different spatial associations may exhibit varying reliability, and competing geometric constraints from uncertain associations can compromise global reconstruction consistency. To account for such differences, we construct a confidence-weighted association graph~\cite{agarwal2013robust,sunderhauf2012switchable}, where each subsequence is represented as a node, and the adjacent and revisited associations obtained in Sec.~\ref{sec:evidence_association} form the graph edges. For each associated pair $(u,v)$, we estimate a relative Sim(3) transformation $\widehat{\mathbf{T}}_{uv}$ from the reliable geometric correspondences selected through pairwise alignment~\cite{strasdat2010scale,umeyama2002least}. Each edge is assigned a confidence weight $w_{uv}$ based on the average geometric confidence of its selected correspondences, allowing more reliable spatial associations to contribute more strongly to global optimization.
Denoting the resulting association edge set as $\mathcal{A}$, we optimize the global transformation $\mathbf{G}_k\in\mathrm{Sim}(3)$ of each subsequence by minimizing
\begin{equation}
\{\mathbf{G}_k^\star\}
=
\arg\min_{\{\mathbf{G}_k\}}
\sum_{(u,v)\in\mathcal{A}}
w_{uv}
\left\|
\log\left(
\widehat{\mathbf{T}}_{uv}^{-1}
\mathbf{G}_v^{-1}
\mathbf{G}_u
\right)
\right\|_2^2 .
\end{equation}
The optimized transformations are applied to the local point maps and camera poses, progressively refining the global scene geometry and camera trajectories. The refined geometric evidence is further incorporated into the memory atlas as described in Sec.~\ref{sec:structured_evidence}, allowing the accumulated spatial memories to evolve with the reconstructed scene.

\begin{table*}[t]
\caption{
\textbf{Quantitative results of camera pose estimation.}
We report ATE, RTE, and RRE.
All metrics are lower better.
OOM indicates out-of-memory when directly processing the full sequence.
{\setlength{\fboxsep}{1pt}
\raisebox{0.35ex}{\colorbox{yzybest}{\phantom{\rule{1em}{0.3em}}}}} and
{\setlength{\fboxsep}{1pt}
\raisebox{0.35ex}{\colorbox{yzysecond}{\phantom{\rule{1em}{0.3em}}}}}
indicate the best and second-best results, respectively.
}

\label{tab:camera_pose}
\centering
\renewcommand{\arraystretch}{1.02}
\renewcommand{\tabcolsep}{5pt}
\resizebox{\linewidth}{!}{
\begin{tabular}{@{}llccc|ccc|ccc@{}}
\toprule
 &    &
 \multicolumn{3}{c}{\textbf{TUM~\cite{sturm2012benchmark}}}
 & \multicolumn{3}{c}{\textbf{ETH3D~\cite{schops2019bad}}}
 & \multicolumn{3}{c}{\textbf{BONN~\cite{palazzolo2019refusion}}} \\
\cmidrule(lr){3-5} \cmidrule(lr){6-8} \cmidrule(lr){9-11}
 & \textbf{Method}
 & {ATE (m) $\downarrow$} & {RTE (m) $\downarrow$} & {RRE (deg) $\downarrow$}
 & {ATE (m) $\downarrow$} & {RTE (m) $\downarrow$} & {RRE (deg) $\downarrow$}
 & {ATE (m) $\downarrow$} & {RTE (m) $\downarrow$} & {RRE (deg) $\downarrow$} \\
\midrule

 & \cg VGGT~\cite{wang2025vggt}
 & \cg OOM & \cg OOM & \cg OOM
 & \cg OOM & \cg OOM & \cg OOM
 & \cg OOM & \cg OOM & \cg OOM \\

 & \cg $\pi^3$~\cite{wang2025pi}
 & \cg OOM & \cg OOM & \cg OOM
 & \cg OOM & \cg OOM & \cg OOM
 & \cg OOM & \cg OOM & \cg OOM \\

\midrule
 & CUT3R~\cite{wang2025continuous}
 & 0.866 & 0.963 & 40.189
 & 2.895 & 2.537 & 43.040
 & 0.319 & \firstc{\textbf{0.561}} & 58.127 \\

 & TTT3R~\cite{chen2025ttt3r}
 & 0.317 & 0.385 & 9.923
 & 1.317 & 0.939 & 10.326
 & 0.149 & \secondc{0.759} & 47.509 \\

 & VGGT-Long~\cite{deng2025vggt}
 & 0.325 & 0.489 & 25.209
 & 1.292 & 1.701 & 32.922
 & 0.123 & 0.787 & \secondc{47.426} \\

 & $\pi$-Long
 & \secondc{0.208} & \secondc{0.279} & 7.805
 & \secondc{0.562} & \secondc{0.455} & 13.654
 & \secondc{0.094} & 0.770 & 48.008 \\

 & Scal3R~\cite{xie2026scal3r}
 & 0.267 & 0.329 & \firstc{\textbf{5.724}}
 & 0.807 & 0.590 & \firstc{\textbf{7.002}}
 & 0.117 & 0.779 & 49.093 \\

 & \textbf{Ours}
 & \firstc{\textbf{0.150}} & \firstc{\textbf{0.211}} & \secondc{6.974}
 & \firstc{\textbf{0.516}} & \firstc{\textbf{0.444}} & \secondc{9.322}
 & \firstc{\textbf{0.085}} & 0.779 & \firstc{\textbf{45.890}} \\

\bottomrule
\end{tabular}
}
\vspace{-1em}
\end{table*}

\begin{figure*}[t]
  \centering
  \includegraphics[width=\linewidth]{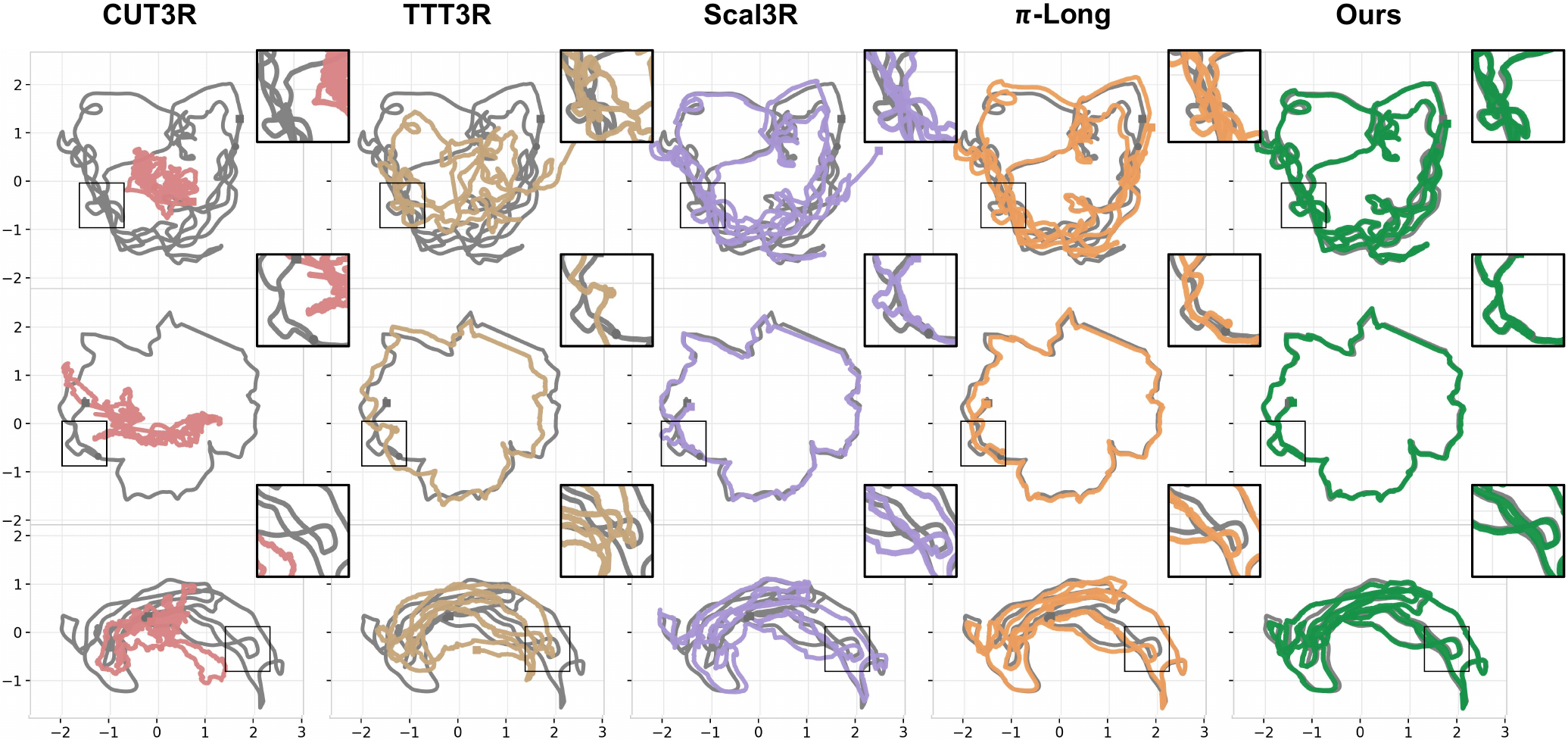}
  \caption{\textbf{Qualitative results of camera trajectory estimation.}
  We compare the estimated camera trajectories of Construct3R with those of representative baseline methods.
  Construct3R produces more accurate and globally consistent camera trajectories, exhibiting reduced accumulated drift and better alignment with the ground truth.
  Additional qualitative results are provided in the appendix.
}
  \label{fig:camera_pose}
  \vspace{-1em}
\end{figure*}

%% file: sec/4_exps.tex
\section{Experiments}
\label{sec:exps}

We evaluate Construct3R mainly on two complementary long-sequence 3D reconstruction tasks:
camera trajectory estimation and point cloud reconstruction.
The former measures whether a method can maintain globally consistent camera motion over long videos, while the latter evaluates whether the geometry remains accurate and complete after cross-subsequence integration.
All experiments are conducted on a single NVIDIA RTX 4090 GPU.
For fair comparison, all methods are evaluated on the same input sequences and under the same metric protocols.

\paragraph{\textbf{Baselines.}}
We compare Construct3R with several methods.
VGGT~\cite{wang2025vggt} and $\pi^3$~\cite{wang2025pi} are included as direct feed-forward baselines.
For scalable long-sequence reconstruction, we compare with CUT3R~\cite{wang2025continuous}, TTT3R~\cite{chen2025ttt3r}, VGGT-Long~\cite{deng2025vggt}, and Scal3R~\cite{xie2026scal3r}.
In addition, we introduce a strong subsequence-based baseline, denoted as $\pi$-Long, which follows the standard split-and-fuse configuration for long-sequence reconstruction and uses $\pi^3$ as the base model.

\begin{table*}[t]
\caption{
\textbf{Quantitative results of point-cloud reconstruction.}
We evaluate reconstruction quality on ETH3D and NRGBD using Chamfer distance (Chamfer), accuracy (Acc.), completeness (Comp.), normal consistency (NC), and F-score at 5 cm (F@5cm).
The results demonstrate that Construct3R achieves more accurate and complete point-cloud reconstructions across both benchmarks.
}
\label{tab:point_cloud_quality}
\centering
\renewcommand{\arraystretch}{1.22}
\renewcommand{\tabcolsep}{7pt}
\resizebox{\linewidth}{!}{
\begin{tabular}{@{}llccccc|ccccc@{}}
\toprule
 &    &
 \multicolumn{5}{c}{\textbf{ETH3D~\cite{schops2019bad}}}
 & \multicolumn{5}{c}{\textbf{NRGBD~\cite{azinovic2022neural}}} \\
\cmidrule(lr){3-7} \cmidrule(lr){8-12}
 & \textbf{Method}
 & {Chamfer $\downarrow$} & {Acc. $\downarrow$} & {Comp. $\downarrow$} & {NC $\uparrow$} & {F@5cm $\uparrow$}
 & {Chamfer $\downarrow$} & {Acc. $\downarrow$} & {Comp. $\downarrow$} & {NC $\uparrow$} & {F@5cm $\uparrow$} \\
\midrule

 & \cg VGGT~\cite{wang2025vggt}
 & \cg OOM & \cg OOM & \cg OOM & \cg OOM & \cg OOM
 & \cg OOM & \cg OOM & \cg OOM & \cg OOM & \cg OOM \\

 & \cg $\pi^3$~\cite{wang2025pi}
 & \cg OOM & \cg OOM & \cg OOM & \cg OOM & \cg OOM
 & \cg OOM & \cg OOM & \cg OOM & \cg OOM & \cg OOM \\

\midrule
 & CUT3R~\cite{wang2025continuous}
 & 140.049 & 62.803 & 217.294 & 0.536 & 3.995
 & 73.239 & 50.051 & 96.427 & 0.575 & 9.009 \\

 & TTT3R~\cite{chen2025ttt3r}
 & 102.590 & 36.604 & 168.575 & 0.610 & 7.274
 & 41.287 & 26.162 & 56.413 & 0.647 & 22.236 \\

 & VGGT-Long~\cite{deng2025vggt}
 & 50.551 & 56.748 & 44.354 & 0.618 & 19.834
 & 6.097 & 5.334 & 6.860 & 0.857 & 68.878 \\

 & $\pi$-Long
 & 41.536 & 37.775 & 45.296 & \secondc{0.686} & \secondc{32.655}
 & \secondc{4.973} & 4.412 & \secondc{5.535} & \firstc{\textbf{0.876}} & 68.917 \\

 & Scal3R~\cite{xie2026scal3r}
 & \secondc{33.790} & \secondc{36.451} & \secondc{31.129} & 0.658 & 26.203
 & 7.669 & \secondc{4.231} & 11.106 & 0.829 & \secondc{71.203} \\

 & \textbf{Ours}
 & \firstc{\textbf{27.362}} & \firstc{\textbf{31.094}} & \firstc{\textbf{23.629}} & \firstc{\textbf{0.709}} & \firstc{\textbf{36.450}}
 & \firstc{\textbf{4.680}} & \firstc{\textbf{4.104}} & \firstc{\textbf{5.256}} & \secondc{0.875} & \firstc{\textbf{73.363}} \\

\bottomrule
\end{tabular}
}
\vspace{-9mm}
\begin{flushleft}
\end{flushleft}
\end{table*}

\begin{figure*}[t]
  \centering
  \includegraphics[width=\linewidth]{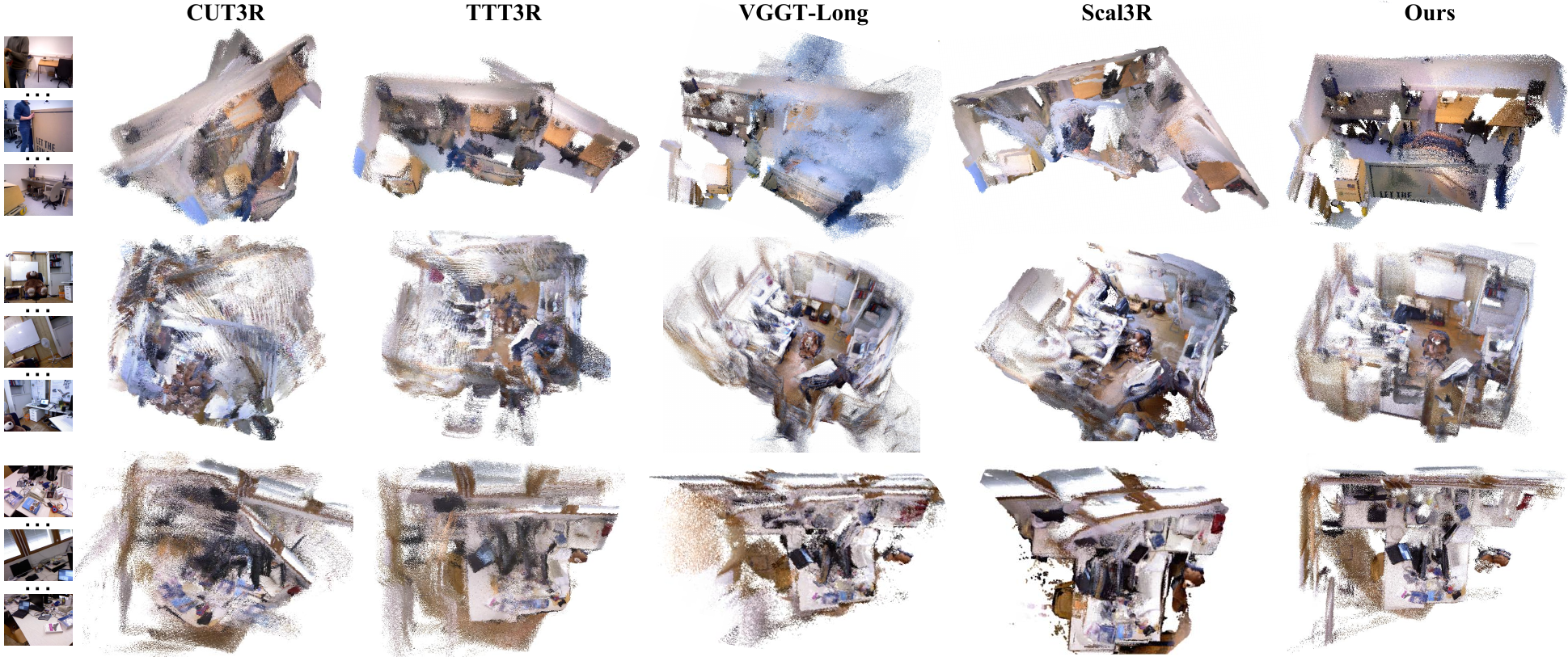}
  \caption{\textbf{Qualitative results of point-cloud reconstruction.}
  We compare Construct3R with representative baseline methods on long-sequence reconstruction.
  Construct3R produces more complete and geometrically consistent reconstructions, with fewer missing regions, reduced geometric distortions, and better-preserved scene structures.
  Additional qualitative results are provided in the appendix.
}
  \vspace{-10pt}
  \label{fig:pose_vis_single}
\end{figure*}

\subsection{Trajectory Evaluation}
\label{sec:traj_eval}

\paragraph{Datasets and Metrics.}
For camera trajectory evaluation, we use TUM~\cite{sturm2012benchmark}, ETH3D~\cite{schops2019bad}, and BONN~\cite{palazzolo2019refusion}, which collectively cover challenging scenarios involving complex camera motion, partial occlusions, and long-range revisits.
We report ATE, RTE, and RRE to evaluate both global trajectory accuracy and accumulated drift~\cite{sturm2012benchmark,wang2025continuous,deng2025vggt}. 

\paragraph{Results.}
As shown in Table~\ref{tab:camera_pose}, Construct3R achieves the lowest ATE across all three datasets, demonstrating improved global trajectory accuracy. It also obtains the best RTE on TUM and ETH3D, indicating more consistent relative translation estimates.
Although some baselines perform better on individual relative pose metrics, Construct3R consistently achieves superior global trajectory accuracy, highlighting the effectiveness of memory-guided spatial associations in reducing accumulated drift.
The qualitative comparisons in Fig.~\ref{fig:camera_pose} further show that Construct3R produces trajectories that more closely follow the ground truth.

\begin{table*}[t]
\vspace{-1em}
\caption{
\textbf{Quantitative results of downstream spatial reasoning on VSI-Bench.}
We compare the performance of Qwen3-VL-8B-Instruct and LLaVA-Video-7B with and without the structured memory atlas across eight spatial reasoning tasks.
Numerical questions are evaluated using Mean Relative Accuracy (MRA), while multiple-choice questions use accuracy.
The average equally weights all eight categories.
Higher values indicate better performance, with the better result within each model highlighted in bold.
}
\label{tab:spatial_reasoning}
\centering
\renewcommand{\arraystretch}{1.2}
\setlength{\tabcolsep}{7pt}
\resizebox{\linewidth}{!}{
\begin{tabular}{@{}llccccccccc@{}}
\toprule
\textbf{Model} & \textbf{Setting}
& \textbf{Count}
& \textbf{Obj. Size}
& \textbf{Room Size}
& \textbf{Abs. Dist.}
& \textbf{Rel. Dist.}
& \textbf{Rel. Dir.}
& \textbf{Route}
& \textbf{Order}
& \textbf{Avg.} \\
\midrule

Qwen3-VL-8B-Instruct~\cite{bai2025qwen3} & Baseline
& 67.68 & 73.61 & 61.15 & 45.97
& 54.37 & 47.01 & 32.99 & 65.37 & 56.02 \\

& + Memory Atlas
& \textbf{67.92} & \textbf{74.06} & \textbf{63.37}
& \textbf{48.14} & \textbf{57.18} & \textbf{50.30}
& \textbf{37.11} & \textbf{66.02} & \textbf{58.01} \\

\midrule

LLaVA-Video-7B~\cite{zhang2024llava} & Baseline
& 48.12 & 45.70 & 24.20 & 12.82
& 42.54 & 41.87 & 34.54 & 30.91 & 35.09 \\

& + Memory Atlas
& \textbf{51.58} & \textbf{45.78} & \textbf{27.88}
& \textbf{20.31} & \textbf{43.24} & \textbf{42.33}
& \textbf{36.60} & \textbf{31.60} & \textbf{37.42} \\

\bottomrule
\end{tabular}
}
\vspace{-1em}
\end{table*}

\subsection{Geometry Evaluation}\label{sec:geo_eval}

\paragraph{Datasets and Metrics.}
For point cloud reconstruction, we evaluate on ETH3D~\cite{schops2019bad} and NRGBD~\cite{azinovic2022neural}. 
ETH3D contains larger-scale scenes with challenging viewpoint changes and diverse trajectories, while NRGBD provides sequences with dense ground-truth geometry for fine-grained reconstruction evaluation.
We report Chamfer distance, Accuracy, Completion, Normal Consistency (NC), and F-score at 5cm (F@5cm), following prior works~\cite{schops2017multi,wang2025continuous,deng2025vggt}.


\paragraph{Results.}
As shown in Table~\ref{tab:point_cloud_quality}, Construct3R achieves the best performance on the vast majority of evaluation metrics across ETH3D and NRGBD. 
The improvements in Chamfer distance, completeness, and F@5cm indicate more accurate and complete reconstructions, highlighting the effectiveness of memory-guided spatial associations in reducing cross-subsequence misalignment and improving global geometric consistency.
Qualitative comparisons in Fig.~\ref{fig:pose_vis_single} further show that Construct3R produces more complete scene structures with fewer geometric distortions than the baselines.

\subsection{Downstream Spatial Reasoning}
\label{sec:spatial_reasoning}

\begin{figure}[t]
  \centering
  \includegraphics[width=\linewidth]{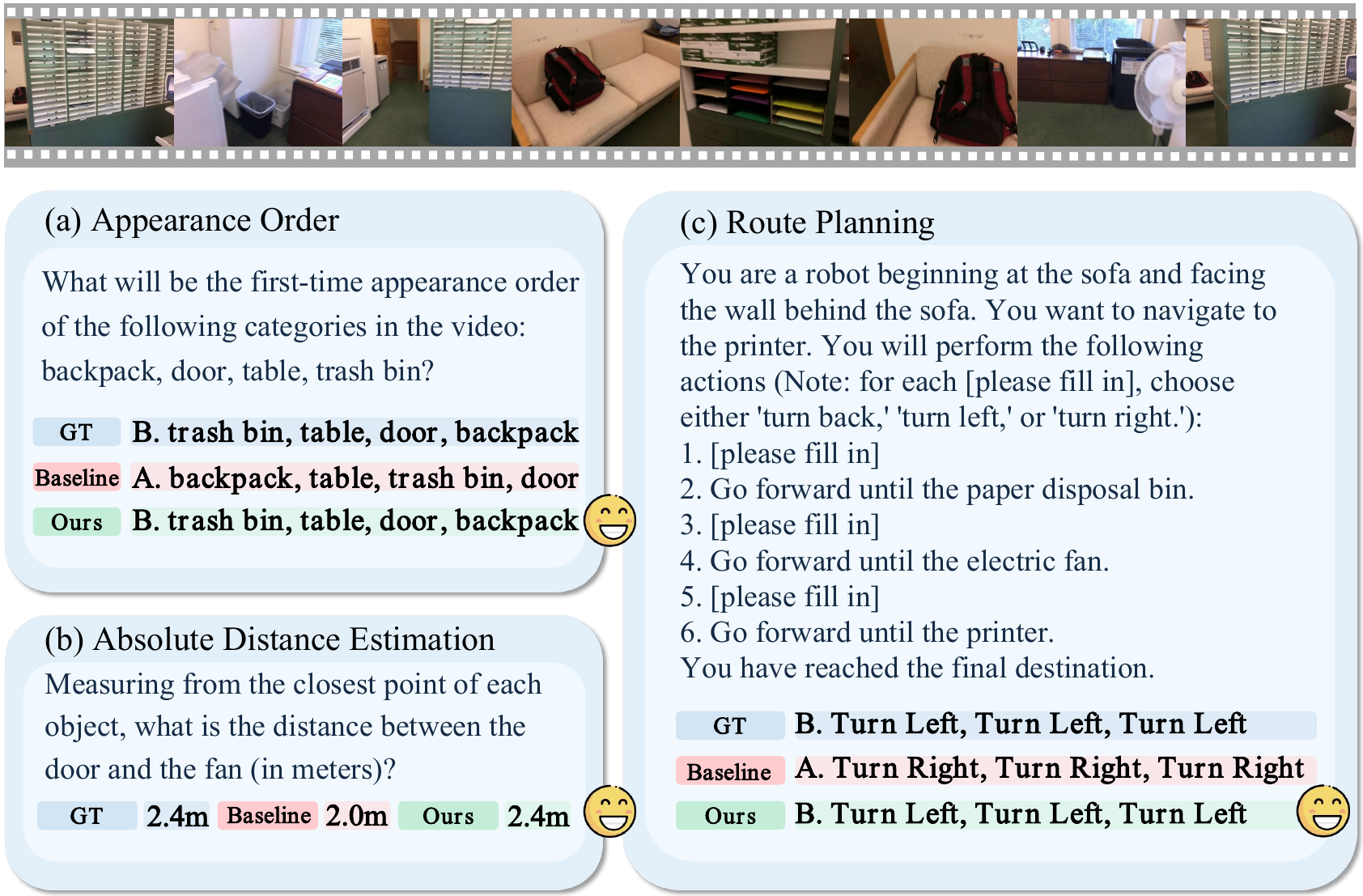}
  \caption{
  \textbf{Qualitative results of downstream spatial reasoning on VSI-Bench.}
  We compare baseline predictions with those augmented by the structured memory atlas on three representative spatial reasoning tasks.
  With additional spatial memory, the models produce more accurate answers that better match the ground truth.
}
  \vspace{-10pt}
  \label{fig:vsi-bench}
\end{figure}

\paragraph{Experimental Setup.}
To evaluate the utility of the constructed spatial memory beyond 3D reconstruction, we investigate whether it can serve as external memory for downstream video spatial reasoning. Following prior work~\cite{li2025seeground}, we convert the structured memory atlas into multi-view renderings and textual spatial prompts, which are provided alongside the original video and corresponding questions to frozen Qwen3-VL-8B-Instruct~\cite{bai2025qwen3} and LLaVA-Video-7B~\cite{zhang2024llava} models without additional training. We conduct experiments on VSI-Bench~\cite{yang2025thinking}, comprising 5,130 questions across 288 scenes and eight spatial reasoning tasks. Numerical questions are evaluated using Mean Relative Accuracy (MRA), while multiple-choice questions use accuracy. The overall score equally averages the eight task categories, with relative direction averaged across three difficulty levels.
\vspace{-3pt}
\paragraph{Results.}
As shown in Table~\ref{tab:spatial_reasoning}, incorporating the structured memory atlas improves performance across all eight tasks for both models. The average score increases from 56.02 to 58.01 for Qwen3-VL-8B-Instruct and from 35.09 to 37.42 for LLaVA-Video-7B. The qualitative examples in Fig.~\ref{fig:vsi-bench} further illustrate that memory-augmented models provide more accurate answers to appearance order, distance estimation, and route planning questions. These results demonstrate that the persistent spatial memory constructed by Construct3R provides reusable spatial context for downstream reasoning, extending its utility beyond 3D reconstruction.

\subsection{Ablation Study}
\label{sec:ablation}

We conduct an ablation study to investigate the contributions of different components of Construct3R. Starting from the $\pi$-Long baseline, we progressively incorporate global refinement, long-range spatial associations established using the structured memory atlas, and the spatial association mechanism, which further leverages complementary correspondences to improve association reliability.

\begin{table}[t]
\caption{
\textbf{Ablation study.}
We conduct an ablation study on a TUM sequence by progressively incorporating three key components of our Construct3R into the baseline: Refinement Strategy (Ref.), Memory Atlas (Mem. Atlas), and Association Mechanism (Full).
}
\label{tab:ablation}
\centering
\renewcommand{\arraystretch}{1.18}
\setlength{\tabcolsep}{3pt}
\resizebox{\linewidth}{!}{
\begin{tabular}{@{}lccc|ccc@{}}
\toprule
& \multicolumn{3}{c}{\textbf{Camera Pose Estimation}}
& \multicolumn{3}{c}{\textbf{Point-cloud Reconstruction}} \\
\cmidrule(lr){2-4} \cmidrule(lr){5-7}

\textbf{Variant}
& \textbf{ATE $\downarrow$}
& \textbf{RTE $\downarrow$}
& \textbf{RRE $\downarrow$}
& \textbf{Comp. $\downarrow$}
& \textbf{Chamfer $\downarrow$}
& \textbf{F@5cm $\uparrow$} \\
\midrule

Baseline
& 0.964 & 1.231 & 17.908
& 168.246 & 149.726 & 2.29 \\

+ Ref.
& 0.902 & 1.215 & 17.759
& 162.742 & 141.914 & 2.51 \\

+ Mem. Atlas
& 0.366 & 0.547 & 8.403
& 53.126 & 51.783 & 8.95 \\

Full
& \textbf{0.277} & \textbf{0.402} & \textbf{6.920}
& \textbf{32.719} & \textbf{35.325} & \textbf{9.91} \\

\bottomrule
\end{tabular}
}
\vspace{-10pt}
\end{table}

As shown in Table~\ref{tab:ablation}, introducing global refinement alone yields only modest improvements.
Incorporating memory-guided spatial associations substantially improves both camera pose estimation and reconstruction quality, as accumulated spatial memories provide persistent scene information for recognizing revisited regions and connecting temporally distant subsequences. These improvements highlight the importance of reliable long-range associations in reducing accumulated trajectory drift and maintaining geometric consistency across fragmented local reconstructions.
The full association mechanism further improves both tasks by integrating multiple complementary correspondences to establish more reliable spatial associations.
These results highlight the importance of persistent spatial memory and reliable cross-subsequence associations in maintaining globally consistent scene geometry and accurate camera trajectories.

%% file: sec/5_conclusion.tex
\section{Conclusion}
\label{sec:conclusion}

In this paper, we present Construct3R, a framework inspired by constructivist perception that continually integrates incoming observations with accumulated spatial memories to maintain a coherent spatial understanding throughout long-sequence 3D reconstruction.
Construct3R integrates local geometric and semantic information into a structured memory atlas, preserving recognizable spatial memories across partial observations. By exploiting complementary correspondences, the proposed spatial association mechanism establishes reliable connections across adjacent and revisited subsequences. These associations guide pairwise alignment and global refinement, progressively improving scene geometry and camera poses while updating the spatial memory. Extensive experiments demonstrate that Construct3R achieves more accurate camera trajectories and more complete, geometrically consistent reconstructions compared with existing methods. Furthermore, downstream spatial reasoning experiments show that the constructed memory can serve as reusable scene knowledge to support spatial understanding beyond 3D reconstruction, highlighting the broader potential of persistent spatial memory.

%% file: sec/6_appendix.tex
\clearpage
\setcounter{page}{1}
\maketitlesupplementary

\startcontents[supp]



\vspace{0.8em}

\section{Methodological Details and Analysis}

\subsection{Overall Algorithm}
\label{app:overall_algorithm}

We summarize the overall pipeline of Construct3R in
Algorithm~\ref{alg:construct3r}, highlighting how
structured spatial memory is constructed and leveraged
throughout long-sequence reconstruction.
Unlike conventional subsequence-based approaches that
primarily rely on appearance-based retrieval and
point-level geometric correspondences, Construct3R
integrates instance-level semantic and geometric evidence
into a reusable Structured Memory Atlas.

The accumulated memory supports two complementary
stages of spatial association.
First, semantic and relational evidence from the atlas
is used to verify appearance-based revisit candidates,
establishing more reliable long-range connections.
Second, instance-level geometric evidence further guides
correspondence selection during pairwise alignment,
suppressing inconsistent regions while preserving
informative geometric support.
The resulting associations are integrated through
confidence-weighted global refinement, and the optimized
geometry is subsequently used to consolidate the
memory atlas.
Together, these interconnected operations enable
accumulated spatial understanding to directly support
long-sequence 3D reconstruction.

\begin{algorithm*}[t]
\caption{Overall Pipeline of Construct3R}
\label{alg:construct3r}
\begin{algorithmic}[1]
\Require Image sequence $\mathcal{I}=\{I_t\}_{t=1}^{N}$
\Ensure Global reconstruction $\mathcal{R}$,
structured memory atlas $\mathcal{B}$

\State Partition $\mathcal{I}$ into overlapping subsequences
$\{\mathcal{S}^{(k)}\}_{k=1}^{K}$;
initialize $\mathcal{B}\gets\emptyset$.

\Statex \textbf{1. Structured Memory Atlas}
\For{$k=1,\ldots,K$}
    \State Predict local point maps $\mathbf{P}^{(k)}$,
    confidence maps $\mathbf{C}^{(k)}$, and camera poses
    $\mathbf{T}^{(k)}$.
    \State Discover instance masks and object features
    on uniformly sampled anchor frames.
    \State Propagate mask prompts across $\mathcal{S}^{(k)}$
    to obtain temporally consistent instance tracks $\{M_i\}$.
    \State Aggregate multi-frame instance features and
    locations into local memory entries $\mathcal{E}^{(k)}$.
    \State Associate instance observations with local 3D
    geometry and aggregate semantic and geometric
    evidence into $\mathcal{B}$.
\EndFor

\Statex \textbf{2. Spatial Association Mechanism}
\State Initialize $\mathcal{A}$ with adjacent-subsequence
associations from overlapping observations.
\State \textit{Appearance correspondence:}
retrieve candidate frame pairs $\mathcal{C}$
with similarity scores $s_{\mathrm{det}}(u,v)$.
\For{each candidate $(u,v)\in\mathcal{C}$}
    \State Identify the corresponding subsequence pair $(k,l)$.
    \State Retrieve instance-level semantic and
    geometric evidence from $\mathcal{B}$.
    \State \textit{Semantic correspondence:}
    obtain instance matches $\mathcal{P}_{kl}$
    and compute $s_{\mathrm{sem}}(k,l)$
    as their mean cosine similarity.
    \State \textit{Relational correspondence:}
    compute $s_{\mathrm{rel}}(k,l)$ by comparing
    the relative spatial configurations of matched
    instance centers.
    \State Add $(k,l)$ to $\mathcal{A}$ if the joint evidence from $s_{\mathrm{det}}(u,v)$, $s_{\mathrm{sem}}(k,l)$, and $s_{\mathrm{rel}}(k,l)$ supports a revisit.

\EndFor

\Statex \textbf{3. Geometrically Consistent Refinement Strategy}
\Statex \textit{Pairwise alignment}
\For{each associated pair $(k,l)\in\mathcal{A}$}
    \State Select geometric correspondences based on
    local geometry confidence, and estimate
    an initial transformation $\widehat{\mathbf{T}}_{kl}^{(0)}$.
    \State Evaluate instance-wise reprojection
    discrepancies $\delta(o)$ using instance
    regions from $\mathcal{B}$.
    \State Exclude geometrically inconsistent regions
    and select final correspondences $\mathcal{Q}_{kl}$
    based on confidence and spatial coverage.
    \State Estimate $\widehat{\mathbf{T}}_{kl}$ through
    confidence-weighted Sim(3) alignment of $\mathcal{Q}_{kl}$.
    \State Compute alignment consistency $m_{kl}$
    from residuals and map it to $w_{kl}$
    through log compression and contrast adjustment.
\EndFor

\Statex \textit{Global refinement}
\State Optimize global Sim(3) transformations
$\{\mathbf{G}_k^\star\}$ using the association graph
$\{(k,l,\widehat{\mathbf{T}}_{kl},w_{kl})\}_{(k,l)\in\mathcal{A}}$.
\State Transform local point maps and camera poses
by $\{\mathbf{G}_k^\star\}$ to obtain $\mathcal{R}$.
\State $\mathcal{B}\gets$
\Call{UpdateAtlas}{$
\mathcal{B},\{\mathcal{E}^{(k)}\},
\mathcal{R},\{\mathbf{C}^{(k)}\}$}.
\State \Return $\mathcal{R},\mathcal{B}$
\end{algorithmic}
\end{algorithm*}

\subsection{Implementation Details of Global Refinement}
\label{app:implementation} 

We provide additional details for the construction and optimization of the cross-subsequence association graph.
The graph contains two types of edges: adjacent edges and long-range loop edges.
Adjacent edges connect temporally neighboring subsequences, while loop edges are selected according to the instance-enhanced revisit score.
Formally, the edge set is defined as
\begin{equation}
\mathcal{E}
=
\mathcal{E}_{\mathrm{adj}}
\cup
\mathcal{E}_{\mathrm{loop}},
\qquad
\mathcal{E}_{\mathrm{adj}}
=
\{(k,k+1)\}_{k=1}^{K-1}.
\end{equation}
Here, $K$ is the number of subsequences.
$\mathcal{E}_{\mathrm{loop}}$ contains the long-range loop edges selected according to the instance-enhanced revisit score $s_{\mathrm{loop}}(u,v)$.
In practice, we keep at most top-$K_{\mathrm{loop}}$ loop candidates for each subsequence to avoid adding redundant or weak loop constraints, following VGGT-Long~\cite{deng2025vggt}.

\begin{figure*}[t]
  \centering
  \includegraphics[width=1\textwidth]{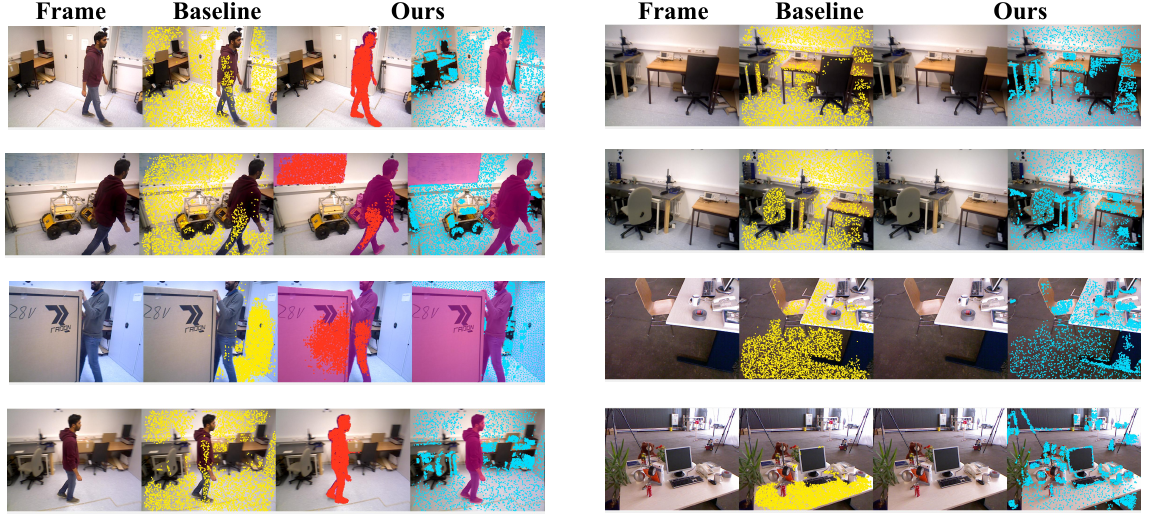}
  \vspace{-2em}
\caption{
\textbf{Qualitative comparison of alignment support selection.}
We compare the alignment support selected by the baseline
and Construct3R under different scene conditions.
Yellow points indicate baseline support, red highlights mark
rejected support, and cyan points show our final selection.
Magenta overlays indicate the associated instance regions.
The visualizations illustrate how Construct3R filters support
identified as geometrically inconsistent while retaining
complementary constraints from informative object structures
and background geometry.
}
  \label{fig:supp_merge}
\end{figure*}

For each connected pair $(u,v)\in\mathcal{E}$, we estimate a relative Sim(3) transformation from the selected alignment support.
Let $\mathcal{C}_{uv}$ denote the point-level correspondence set extracted from the two local point maps, where each correspondence $(\mathbf{x},\mathbf{y})$ contains a point $\mathbf{x}$ in subsequence $u$ and its corresponding point $\mathbf{y}$ in subsequence $v$.
The relative transformation is estimated by weighted alignment:
\begin{equation}
\widehat{\mathbf{T}}_{uv}
=
\arg\min_{\mathbf{T}\in\mathrm{Sim}(3)}
\sum_{(\mathbf{x},\mathbf{y})\in\mathcal{C}_{uv}}
\omega_{\mathbf{x},\mathbf{y}}
\left\|
\mathbf{T}\mathbf{x}-\mathbf{y}
\right\|_2^2 ,
\end{equation}
where $\omega_{\mathbf{x},\mathbf{y}}$ is determined by the geometric confidence of the two corresponding points.
This transformation maps points from the local coordinate system of subsequence $u$ to that of subsequence $v$.
We compute an alignment confidence $m_{uv}$ from the selected correspondences and their residuals after alignment.
Specifically, we define
\begin{equation}
r_{\mathbf{x},\mathbf{y}}
=
\left\|
\widehat{\mathbf{T}}_{uv}\mathbf{x}
-
\mathbf{y}
\right\|_2 ,
\end{equation}
and compute
\begin{equation}
m_{uv}
=
\frac{
\sum_{(\mathbf{x},\mathbf{y})\in\mathcal{C}_{uv}}
\omega_{\mathbf{x},\mathbf{y}}
\exp\left(-r_{\mathbf{x},\mathbf{y}}\right)
}{
\sum_{(\mathbf{x},\mathbf{y})\in\mathcal{C}_{uv}}
\omega_{\mathbf{x},\mathbf{y}}
}.
\end{equation}
This confidence is high when the selected correspondences are reliable and well explained by the estimated relative transformation.

We then map the alignment confidence to the graph edge weight.
To reduce the effect of extreme confidence values, we first apply log compression and then sharpen the separation between weak and strong edges:
\begin{equation}
u_{uv}
=
\frac{
\log(1+\alpha m_{uv})
}{
1+\log(1+\alpha m_{uv})
},
\qquad
w_{uv}
=
\frac{
u_{uv}^{\gamma}
}{
u_{uv}^{\gamma}+(1-u_{uv})^{\gamma}
}.
\end{equation}
Here, $\alpha$ controls the strength of log compression and is set to $0.30$, while $\gamma$ controls the contrast of the final edge weight and is set to $6.0$.

Let $\mathbf{G}_k\in\mathrm{Sim}(3)$ denote the transformation from the local coordinate system of subsequence $\mathcal{S}^{(k)}$ to the global coordinate system.
We fix the first subsequence as the reference frame:
\begin{equation}
\mathbf{G}_1=\mathbf{I}.
\end{equation}
The remaining transformations are initialized by chaining adjacent relative transformations:
\begin{equation}
\mathbf{G}_{k+1}^{(0)}
=
\mathbf{G}_{k}^{(0)}
\widehat{\mathbf{T}}_{k,k+1}^{-1},
\qquad 
k=1,\ldots,K-1.
\end{equation}
After initialization, we optimize all subsequence transformations by minimizing the weighted Sim(3) pose graph objective $\mathbf{G}_k^\star$.The logarithm maps the Sim(3) residual to its Lie algebra, allowing the pose graph to be optimized in a vector space.
After optimization, all subsequences are aligned into a unified global coordinate system.

\subsection{Qualitative Analysis of Pairwise Alignment}

To improve correspondence reliability and robustness during pairwise
alignment, we use instance-level geometric consistency checks to
suppress potentially unreliable support and retain complementary
constraints from structurally informative object regions.
Geometric confidence and spatial coverage are jointly considered
to retain spatially distributed support across the remaining
object and background regions.
We examine this selection behavior through a qualitative comparison
with the baseline in Fig.~\ref{fig:supp_merge}.
In the illustrated examples, baseline support tends to concentrate
on large planar areas, whereas our strategy excludes support
identified as geometrically inconsistent and retains complementary
support on object structures alongside background geometry.
These comparisons illustrate how instance guidance can help
balance the rejection of unreliable evidence with the preservation
of geometric coverage for pairwise alignment.

\section{Robustness and Sensitivity Analysis}
\label{app:robustness_sensitivity}

\subsection{Analysis of Robustness Mechanisms}
\label{app:robustness_mechanisms}

Reliable spatial associations are essential for stable 3D reconstruction in scenes with long-range revisits.
To reduce incorrect associations and prevent unreliable evidence from propagating throughout reconstruction, Construct3R incorporates multiple complementary robustness mechanisms without relying on perfectly accurate instance matching.

\paragraph{Appearance-first Revisit Verification.}
Construct3R first employs appearance-based loop detection
to filter out a large number of unlikely revisit pairs
before introducing instance-level information.
The retained candidates are then further verified using
semantic and spatial relational evidence from the
Structured Memory Atlas.
This design leverages instance features as complementary
evidence rather than relying on their accuracy alone,
reducing the influence of unreliable instance observations
on long-range revisit discovery.

\paragraph{Score-prioritized Loop Selection.}
Construct3R retains only the top-$K_{\mathrm{loop}}$ revisit candidates per subsequence according to their joint consistency scores, following VGGT-Long~\cite{deng2025vggt}.
This selection prioritizes strongly supported revisits while limiting weak or redundant loop constraints from entering subsequent geometric alignment.

\paragraph{Instance-wise Geometric Filtering.}
Construct3R further leverages the Structured Memory Atlas during pairwise alignment to evaluate the geometric consistency of instance regions.
Geometrically inconsistent regions are excluded from correspondence selection, reducing the influence of unreliable instance observations.
This provides an additional safeguard against incorrect associations that survive the initial revisit verification.

\paragraph{Confidence-aware Edge Weighting.}
Construct3R assigns graph-edge weights based on the geometric consistency of point-cloud correspondences.
The proposed log compression and contrast adjustment further suppress the contribution of low-confidence alignment constraints during global optimization, mitigating the potential impact of incorrect loop closures on the global reconstruction.

Together, these mechanisms form a multi-stage robustness strategy that progressively verifies spatial associations and suppresses unreliable geometric evidence.
Inspired by constructivist perception, Construct3R integrates accumulated scene understanding with geometric reconstruction, allowing complementary constraints at different stages to jointly support robust long-sequence reconstruction.

\subsection{Instance Robustness}
\label{app:instance_robustness}

To further evaluate the robustness of Construct3R
beyond the above design-level analysis, we conduct
controlled perturbation experiments on TUM to assess
its tolerance to imperfect instance observations.
Our framework introduces instance features as complementary
evidence for appearance-based revisit detection, aiming to
improve detection reliability without requiring consistently
accurate and complete instance tracks.
Specifically, we inject unreliable tracks to simulate false
positives and randomly remove retained tracks to simulate
false negatives.
The two perturbations are evaluated separately, with all other
settings unchanged, allowing us to examine the sensitivity
of the framework to errors and omissions in instance observations.

\paragraph{Injected unreliable tracks.}
Table~\ref{tab:robustness_injected_tracks} reports the effect
of increasing the proportion of injected unreliable tracks.
Errors remain close to the unperturbed setting at $10\%$
and increase as the perturbation level grows, with a larger
translation-error increase at $30\%$.
The results indicate tolerance to the lower tested perturbation
levels, together with a measurable loss of accuracy
under stronger contamination.

\begin{table}[t]
\centering
\caption{
\textbf{Robustness to injected unreliable tracks on TUM.}
Boldface marks the unperturbed configuration.
}
\label{tab:robustness_injected_tracks}
\small
\setlength{\tabcolsep}{5pt}
\renewcommand{\arraystretch}{1.08}
\begin{tabular}{@{}cccc@{}}
\toprule
Injected tracks
& ATE (m) $\downarrow$
& RTE (m) $\downarrow$
& RRE (deg) $\downarrow$ \\
\midrule
\textbf{0\%}
& \textbf{0.150} & \textbf{0.211} & \textbf{6.974} \\
10\% & 0.152 & 0.217 & 6.980 \\
20\% & 0.161 & 0.225 & 7.012 \\
30\% & 0.194 & 0.254 & 7.146 \\
\bottomrule
\end{tabular}
\end{table}

\paragraph{Removed instance tracks.}
Table~\ref{tab:robustness_removed_tracks} reports the effect
of randomly removing retained tracks.
The $10\%$ removal setting produces only small metric changes,
while higher removal ratios lead to larger errors.
This trend suggests that the method can tolerate some missing
instance observations, but its accuracy decreases as more
of the available instance evidence is removed.

\begin{table}[t]
\centering
\caption{
\textbf{Robustness to randomly removed instance tracks on TUM.}
Boldface marks the unperturbed configuration.
}
\label{tab:robustness_removed_tracks}
\small
\setlength{\tabcolsep}{5pt}
\renewcommand{\arraystretch}{1.08}
\begin{tabular}{@{}cccc@{}}
\toprule
Removed tracks
& ATE (m) $\downarrow$
& RTE (m) $\downarrow$
& RRE (deg) $\downarrow$ \\
\midrule
\textbf{0\%}
& \textbf{0.150} & \textbf{0.211} & \textbf{6.974} \\
10\% & 0.152 & 0.213 & 6.981 \\
20\% & 0.158 & 0.228 & 7.212 \\
30\% & 0.184 & 0.241 & 7.241 \\
\bottomrule
\end{tabular}
\end{table}

\paragraph{Instance budget.}
We also vary the maximum number of retained instances
per subsequence.
As shown in Table~\ref{tab:sensitivity_instance_budget},
the lowest reported errors are obtained with four retained
instances, while both smaller and larger budgets yield
higher errors in this experiment.
We therefore use a cap of four in the default configuration.

\begin{table}[t]
\centering
\caption{
\textbf{Sensitivity to the instance budget.}
We vary the maximum number of retained instances
per subsequence.
}
\label{tab:sensitivity_instance_budget}
\small
\setlength{\tabcolsep}{5pt}
\renewcommand{\arraystretch}{1.08}
\begin{tabular}{@{}cccc@{}}
\toprule
Max. instances
& ATE (m) $\downarrow$
& RTE (m) $\downarrow$
& RRE (deg) $\downarrow$ \\
\midrule
0 & 0.201 & 0.259 & 7.548 \\
1 & 0.181 & 0.245 & 7.236 \\
2 & 0.167 & 0.221 & 7.152 \\
\textbf{4}
& \textbf{0.150} & \textbf{0.211} & \textbf{6.974} \\
8 & 0.197 & 0.248 & 7.103 \\
\bottomrule
\end{tabular}
\end{table}

\subsection{Sensitivity to Design Choices}
\label{app:design_sensitivity}

We use a fixed default configuration across all benchmarks.
To assess parameter sensitivity, we vary one parameter at a time
while keeping the remaining settings fixed.
Boldface marks the default configuration in each table.

\paragraph{Graph-edge weighting.}
We evaluate the sensitivity of the Global Refinement component
in Sec.~\ref{sec:spatial_reconstruction} to its weighting parameters.
Specifically, $\alpha$ and $\gamma$ control the log compression
and contrast adjustment used to convert alignment consistency
scores into graph-edge weights, respectively.
As shown in Table~\ref{tab:sensitivity_edge_weights},
varying $\alpha$ produces relatively small changes in the
reported metrics, while $\gamma$ has a more noticeable influence
on translation and rotation accuracy.
The default setting $(\alpha,\gamma)=(0.30,6)$ provides
a balanced trade-off across the evaluated metrics.

\begin{table}[t]
\centering
\caption{
\textbf{Parameter sensitivity of Global Refinement.}
Each nondefault configuration changes one parameter from
the default $(\alpha,\gamma)=(0.30,6)$, shown in bold.
}
\label{tab:sensitivity_edge_weights}
\small
\setlength{\tabcolsep}{5pt}
\renewcommand{\arraystretch}{1.08}
\begin{tabular}{@{}ccccc@{}}
\toprule
$\alpha$ & $\gamma$
& ATE (m) $\downarrow$
& RTE (m) $\downarrow$
& RRE (deg) $\downarrow$ \\
\midrule
0.30 & 3 & 0.204 & 0.259 & 6.881 \\
0.15 & 6 & 0.148 & 0.213 & 6.932 \\
\textbf{0.30} & \textbf{6}
& \textbf{0.150} & \textbf{0.211} & \textbf{6.974} \\
0.45 & 6 & 0.160 & 0.223 & 7.106 \\
0.30 & 9 & 0.155 & 0.217 & 7.526 \\
\bottomrule
\end{tabular}
\end{table}

\paragraph{Subsequence length and overlap.}
We evaluate subsequence length $L$ and overlap $O$ on TUM
while keeping all other settings unchanged.
Table~\ref{tab:sensitivity_subsequence_length} shows higher
translation errors for shorter subsequences, while increasing
$L$ beyond $100$ frames yields no consistent further improvement.
Table~\ref{tab:sensitivity_overlap} shows modest metric variations
across the tested overlap settings, indicating limited
sensitivity within the evaluated range.

\begin{table}[t]
\centering
\caption{
\textbf{Sensitivity to subsequence length on TUM.}
All other settings are fixed.
Boldface marks the default length.
}
\label{tab:sensitivity_subsequence_length}
\small
\setlength{\tabcolsep}{5pt}
\renewcommand{\arraystretch}{1.08}
\begin{tabular}{@{}cccc@{}}
\toprule
$L$ (frames)
& ATE (m) $\downarrow$
& RTE (m) $\downarrow$
& RRE (deg) $\downarrow$ \\
\midrule
50  & 0.182 & 0.262 & 7.125 \\
75  & 0.172 & 0.218 & 7.103 \\
\textbf{100}
& \textbf{0.150} & \textbf{0.211} & \textbf{6.974} \\
125 & 0.148 & 0.215 & 6.981 \\
150 & 0.151 & 0.213 & 7.115 \\
\bottomrule
\end{tabular}
\end{table}

\begin{table}[t]
\centering
\caption{
\textbf{Sensitivity to overlap on TUM.}
All other settings are fixed.
Boldface marks the default overlap.
}
\label{tab:sensitivity_overlap}
\small
\setlength{\tabcolsep}{5pt}
\renewcommand{\arraystretch}{1.08}
\begin{tabular}{@{}cccc@{}}
\toprule
$O$ (frames)
& ATE (m) $\downarrow$
& RTE (m) $\downarrow$
& RRE (deg) $\downarrow$ \\
\midrule
10 & 0.158 & 0.219 & 7.181 \\
20 & 0.149 & 0.208 & 7.100 \\
\textbf{30}
& \textbf{0.150} & \textbf{0.211} & \textbf{6.974} \\
40 & 0.153 & 0.215 & 6.971 \\
50 & 0.150 & 0.217 & 6.928 \\
\bottomrule
\end{tabular}
\end{table}

\section{Additional Qualitative Results}

\subsection{Additional Camera Trajectory Visualizations}
\label{app:trajectory_visualizations}

\begin{figure*}[t]
  \centering
  \includegraphics[width=0.95\textwidth]{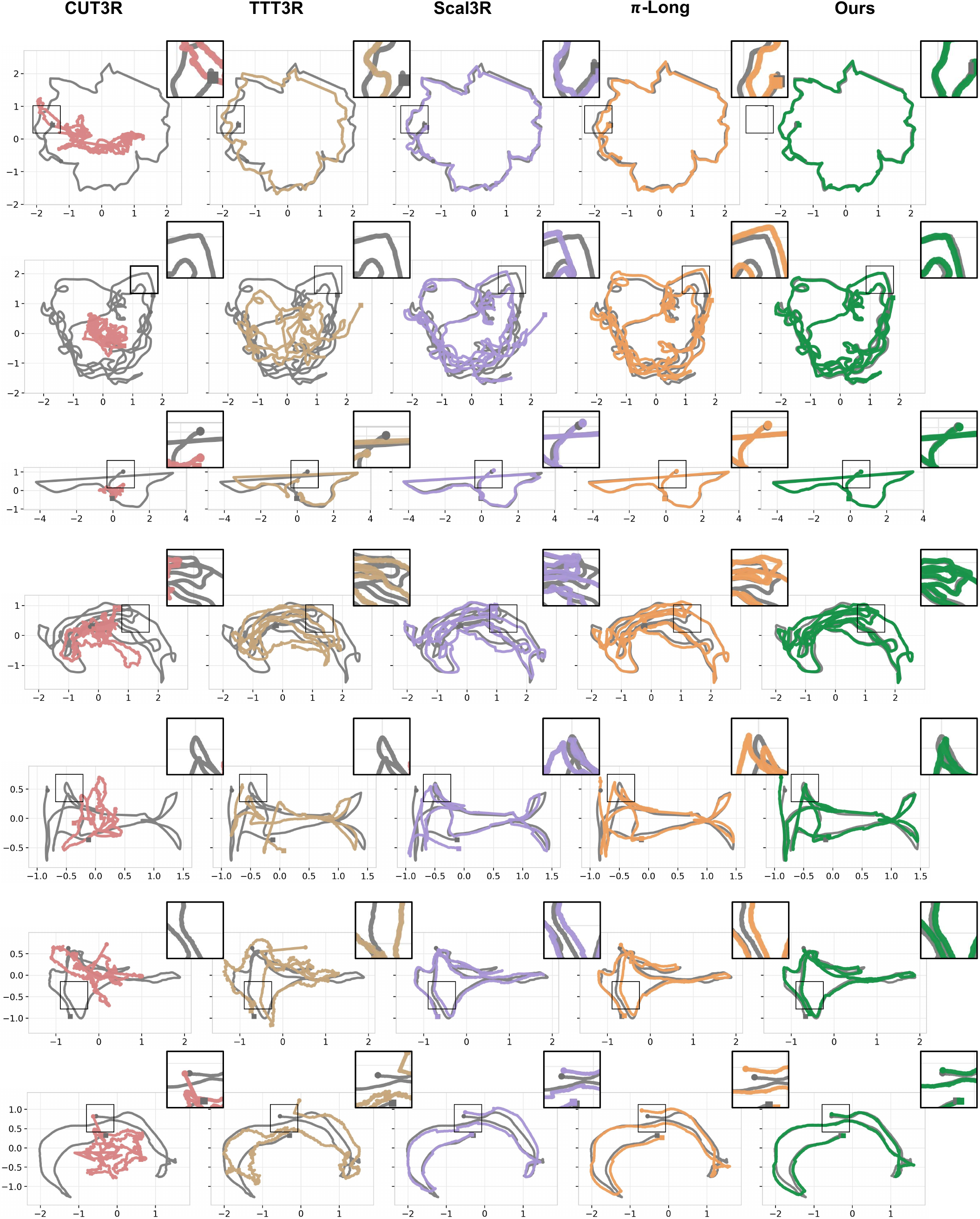}
  \vspace{-0.6em}
  \caption{
  \textbf{Additional visual comparisons of camera trajectory estimation results, Part I.}
  We present per-scene trajectory comparisons between the estimated camera trajectories and the ground truth.
  Gray curves denote the ground-truth trajectories, while colored curves denote the predictions of different methods.
  The zoomed regions highlight challenging trajectory segments where Construct3R better preserves global consistency and reduces drift.
  }
  \label{fig:supp_camera_pose}
  \vspace{-1.0em}
\end{figure*}

\begin{figure*}[t]
  \centering
  \includegraphics[width=0.95\textwidth]{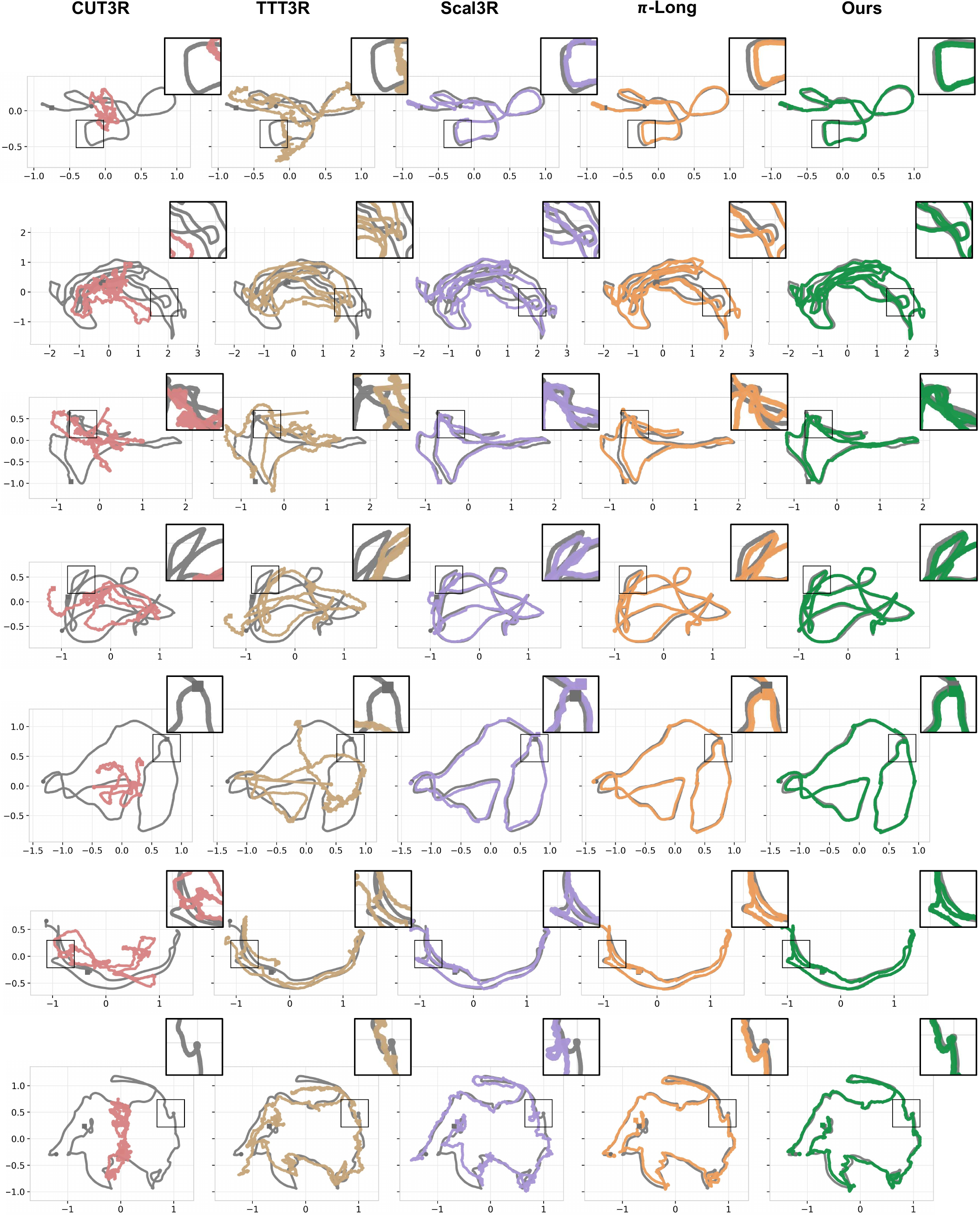}
  \vspace{-0.6em}
  \caption{
  \textbf{Additional visual comparisons of camera trajectory estimation results, Part II.}
  We present per-scene trajectory comparisons between the estimated camera trajectories and the ground truth.
  Gray curves denote the ground-truth trajectories, while colored curves denote the predictions of different methods.
  The zoomed regions highlight challenging trajectory segments where Construct3R better preserves global consistency and reduces drift.
  }
  \label{fig:supp_camera_pose2}
  \vspace{-1.0em}
\end{figure*}

\begin{figure*}[t]
  \centering
  \includegraphics[width=0.95\textwidth]{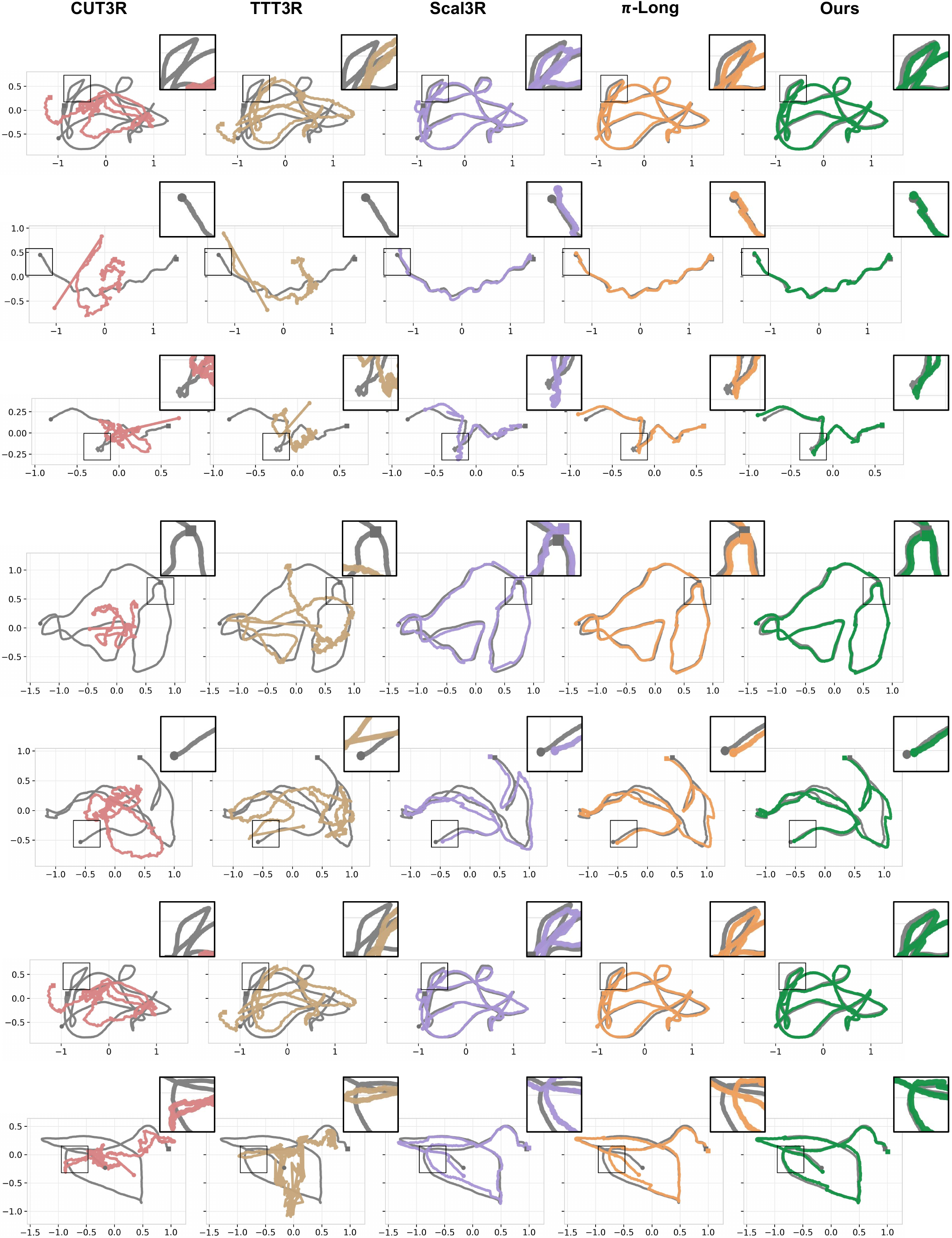}
  \vspace{-0.6em}
  \caption{
  \textbf{Additional visual comparisons of camera trajectory estimation results, Part III.}
  We present per-scene trajectory comparisons between the estimated camera trajectories and the ground truth.
  Gray curves denote the ground-truth trajectories, while colored curves denote the predictions of different methods.
  The zoomed regions highlight challenging trajectory segments where Construct3R better preserves global consistency and reduces drift.
  }
  \label{fig:supp_camera_pose3}
  \vspace{-1.0em}
\end{figure*}

We provide additional camera trajectory visualizations to further evaluate the global consistency of long-sequence reconstruction. Figs.~\ref{fig:supp_camera_pose}, \ref{fig:supp_camera_pose2}, and \ref{fig:supp_camera_pose3} compare the estimated trajectories of different methods against the ground truth across representative long sequences. The zoomed regions highlight challenging segments involving viewpoint changes, revisits, and accumulated drift. Compared with existing baselines, Construct3R more closely follows the ground-truth trajectories, demonstrating the effectiveness of memory-guided spatial associations in reducing accumulated drift and maintaining global trajectory consistency.

\subsection{Additional Point Cloud Reconstruction Visualizations}
\label{app:reconstruction_visualizations}

\begin{figure*}[t]
  \centering
  \includegraphics[width=0.95\textwidth]{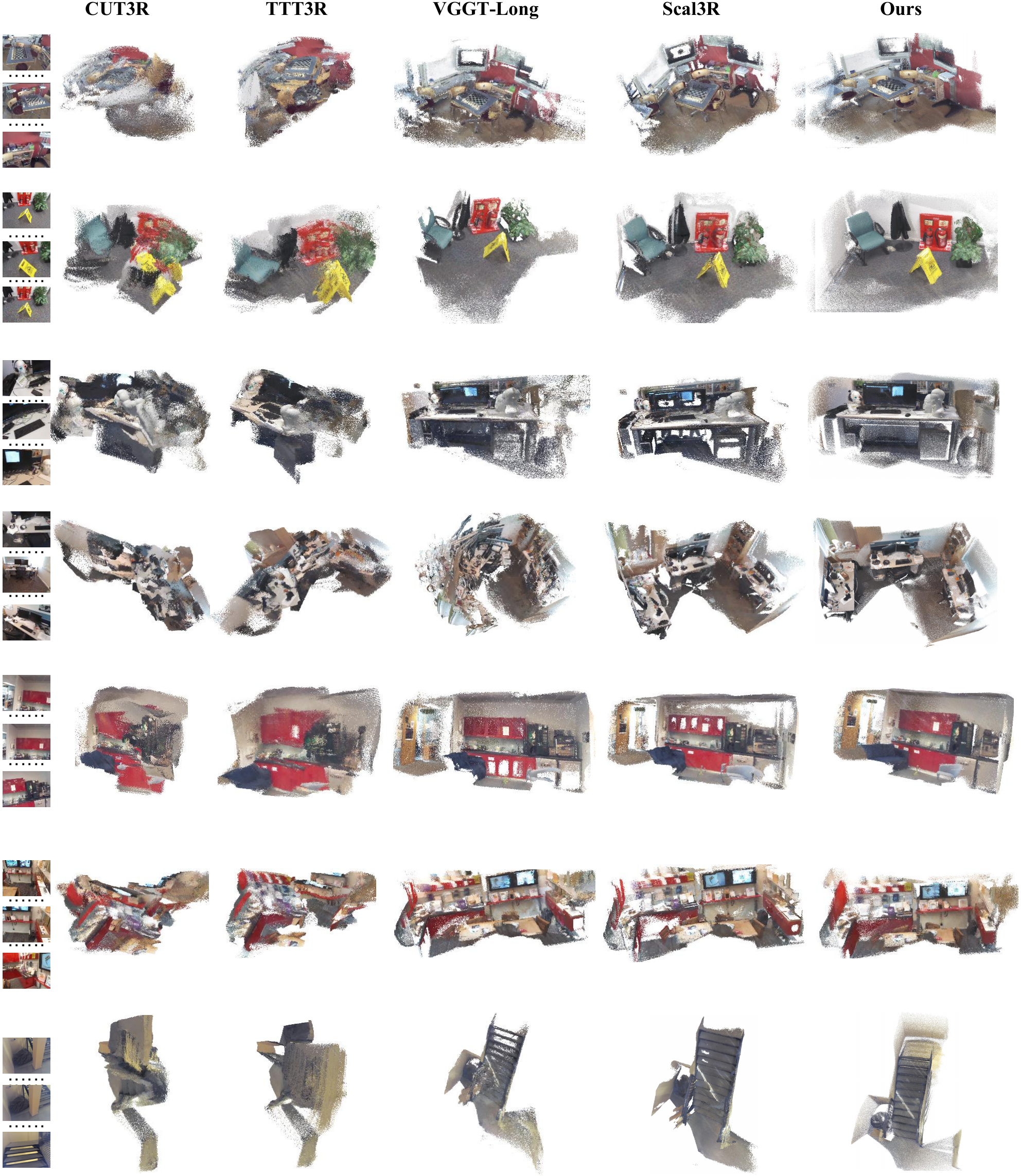}
  \vspace{-0.6em}
  \caption{
\textbf{Additional visual comparisons of point cloud reconstruction results, Part I.}
We present more per-scene visual comparisons of point cloud reconstruction.
These examples highlight cases where Construct3R recovers more complete geometry and preserves clearer scene structures.
}
  \label{fig:supp_cloud_vis1}
  \vspace{-1.0em}
\end{figure*}

\begin{figure*}[t]
  \centering
  \includegraphics[width=0.95\textwidth]{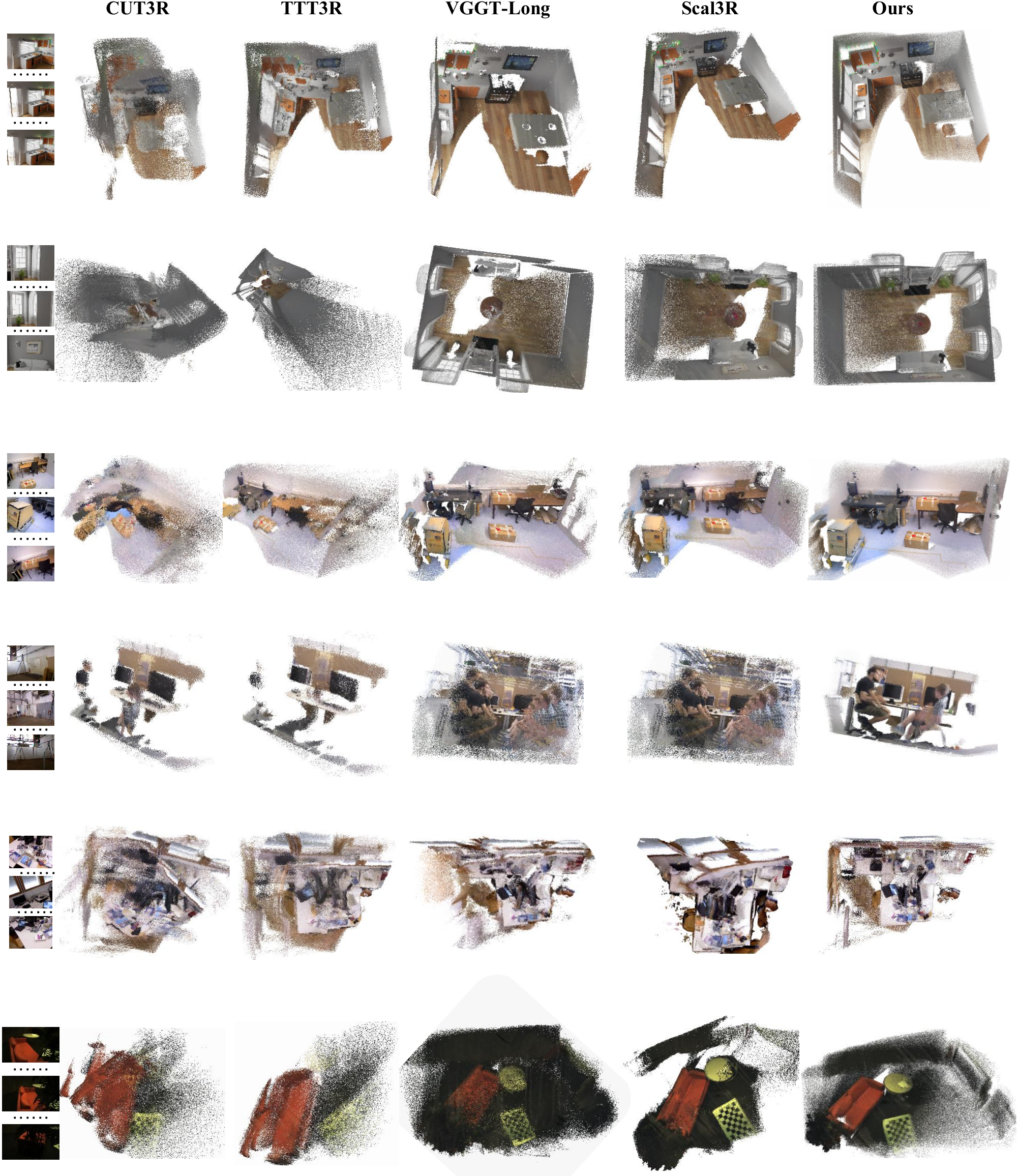}
  \vspace{-0.6em}
  \caption{
\textbf{Additional visual comparisons of point cloud reconstruction results, Part II.}
We present more per-scene visual comparisons of point cloud reconstruction.
These examples highlight cases where Construct3R recovers more complete geometry and preserves clearer scene structures.
}
  \label{fig:supp_cloud_vis2}
  \vspace{-1.0em}
\end{figure*}

\begin{figure*}[t]
  \centering
  \includegraphics[width=0.95\textwidth]{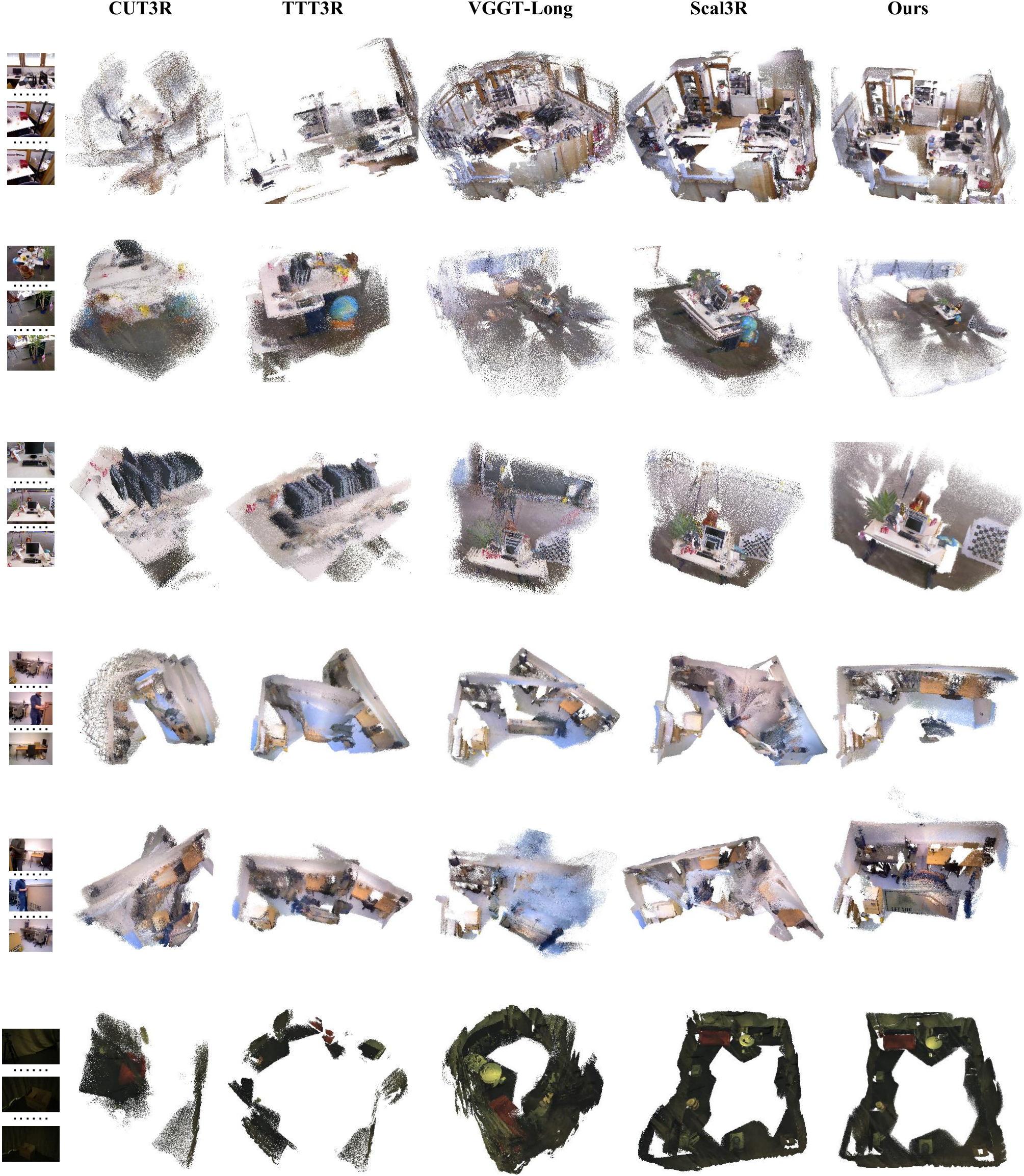}
  \vspace{-0.6em}
  \caption{
\textbf{Additional visual comparisons of point cloud reconstruction results, Part III.}
We present more per-scene visual comparisons of point cloud reconstruction.
These examples highlight cases where Construct3R recovers more complete geometry and preserves clearer scene structures.
}
  \label{fig:supp_cloud_vis3}
  \vspace{-1.0em}
\end{figure*}

\begin{figure*}[t]
  \centering
  \includegraphics[width=0.95\textwidth]{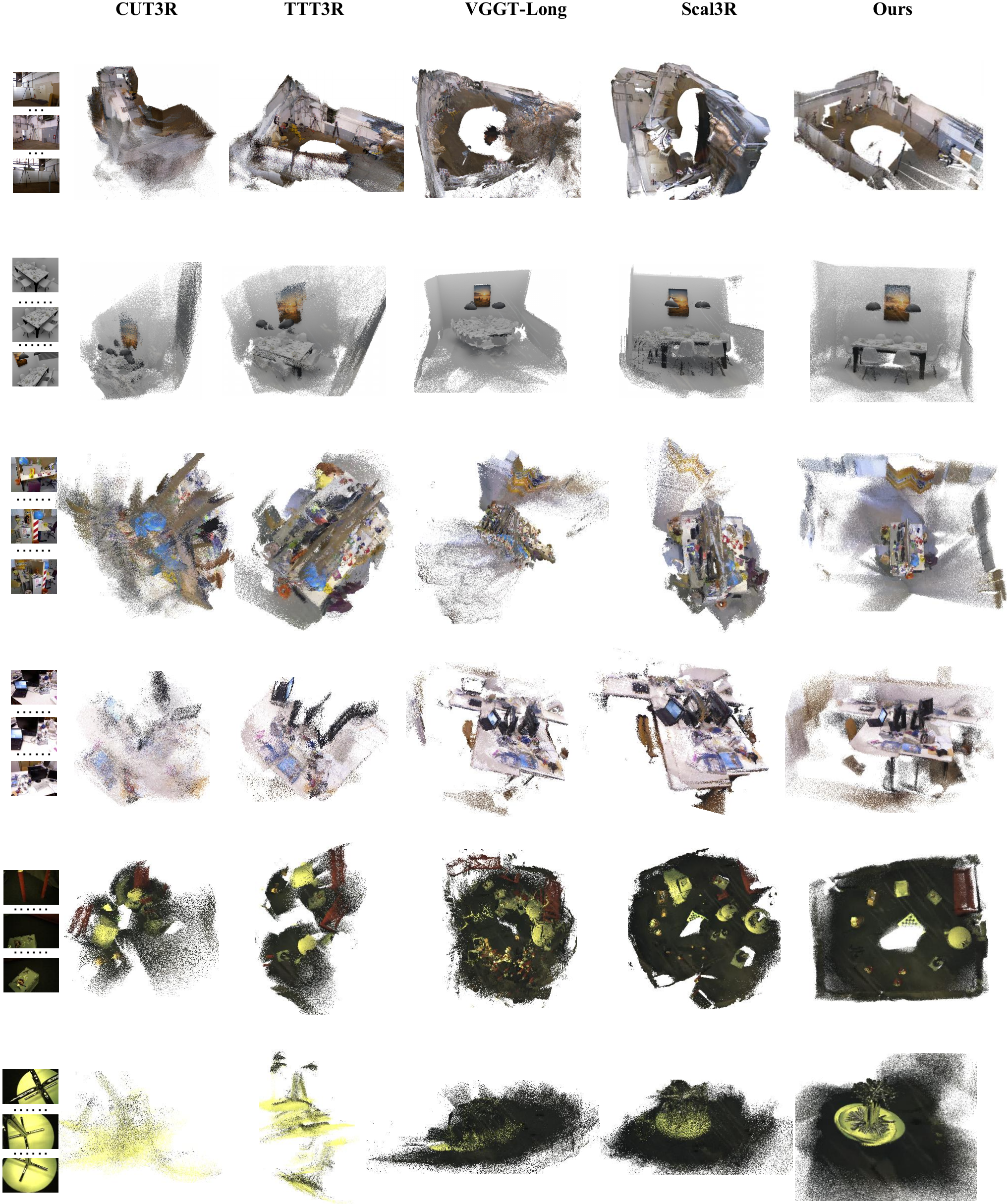}
  \vspace{-0.6em}
  \caption{
\textbf{Additional visual comparisons of point cloud reconstruction results, Part IV.}
We present more per-scene visual comparisons of point cloud reconstruction.
These examples highlight cases where Construct3R recovers more complete geometry and preserves clearer scene structures.
}
  \label{fig:supp_cloud_vis4}
  \vspace{-1.0em}
\end{figure*}

We provide additional point cloud reconstruction visualizations in Figs.~\ref{fig:supp_cloud_vis1}, \ref{fig:supp_cloud_vis2}, \ref{fig:supp_cloud_vis3}, and \ref{fig:supp_cloud_vis4}, covering long sequences with diverse scene layouts and camera motions. Compared with existing baselines, Construct3R produces more complete and geometrically consistent reconstructions, preserving clearer scene structures while reducing visible geometric distortions and misalignment artifacts. These results further demonstrate that reliable spatial associations established through persistent spatial memories contribute to coherent global reconstruction across fragmented subsequences.

\section{Discussion on VLM-based Spatial Intelligence}
Recent advances in vision-language models (VLMs) have extended visual understanding toward spatial reasoning, long-term memory, and embodied intelligence~\cite{yang20253d,hu20263dllm,wang2026sight,wang2026cognimap3d}. However, understanding a physical environment requires more than interpreting individual visual observations; it also involves maintaining coherent spatial knowledge across different viewpoints and over time. This raises an interesting question about how VLMs should organize and accumulate visual experiences to develop a persistent understanding of the world. From the perspective of constructivist perception, spatial understanding can be viewed as a progressive process in which fragmented observations are continuously associated, consolidated, and revised as new evidence becomes available. This perspective suggests a promising direction for future VLM research: moving beyond the passive accumulation of visual context toward the active construction of structured spatial memory. Such memory could serve as an evolving interface between visual perception and language reasoning, potentially supporting more consistent, long-horizon spatial understanding and embodied interaction.

\section{Broader Impacts}
\label{app:broader_impacts}

This work explores how fragmented visual observations can be
progressively associated and consolidated into coherent 3D
scene representations. Improved geometric
estimation~\cite{fang2026dens3r,gao2026more} and reconstruction
consistency may support downstream applications that require
reliable geometry and scene structure. Potential positive
impacts include robotics, augmented and virtual reality,
digital mapping, cultural heritage preservation, and embodied
scene understanding. Consistent modeling of scene geometry
and object identity over time~\cite{wang2026raymap3r,wu2026consistent}
may further support spatial understanding in changing
environments. Such representations may also provide geometric
context for controllable future video
generation~\cite{wang2026kepler4d} and action-conditioned world
modeling for robotic manipulation~\cite{tao2026foreact3d}.

At the same time, improved 3D reconstruction may raise privacy
and security concerns when applied to private, sensitive,
or restricted environments. For example, reconstructing indoor
spaces from long videos could reveal personal belongings
and spatial layouts. Prior work has demonstrated that scene
appearance can be recovered from SfM point clouds and
associated attributes~\cite{pittaluga2019revealing}, highlighting
the privacy risks of retaining and sharing reconstructed
scene data. Such technology could also be misused for
unintended surveillance or unauthorized mapping. To mitigate
these risks, the method should be used with appropriate
consent, respect for dataset licenses and terms of use,
and care when releasing reconstructed scenes and instance
records. In this work, experiments are conducted on existing
public benchmarks, and we do not release sensitive
private-scene data.

\stopcontents[supp]